\documentclass[letterpaper]{article}
\usepackage[preprint]{aaai2027}
\usepackage[hyphens]{url}
\usepackage{graphicx}
\usepackage{natbib}
\usepackage{caption}
\usepackage{booktabs}
\usepackage{amsmath,amssymb}
\usepackage{array,tabularx}
\usepackage{listings}
\usepackage{placeins}

\title{Edge-Authored, Cloud-Advised: Sparse Candidate Guidance for Collaborative LLM Decoding}
\author{
    Yuxia Sun\textsuperscript{\rm 1},
    Zhiwei Huang\textsuperscript{\rm 1},
    Yuxin Liu\textsuperscript{\rm 2},
    Li Zeng\textsuperscript{\rm 3},\\
    Zhongren Liu\textsuperscript{\rm 1},
    Jingcai Guo\textsuperscript{\rm 4},
    Saiqin Long\textsuperscript{\rm 1}
}
\affiliations{
    \textsuperscript{\rm 1}Jinan University, Guangzhou, China\\
    \textsuperscript{\rm 2}Changsha University, Changsha, China\\
    \textsuperscript{\rm 3}Changsha University of Science and Technology, Changsha, China\\
    \textsuperscript{\rm 4}The Hong Kong Polytechnic University, Hong Kong SAR, China
}

\begin{document}

\maketitle

\begin{abstract}
We study information-asymmetric edge--cloud generation, where a stronger cloud model observes only cloud-visible context and the committed prefix, while the edge additionally holds local-only policy or state and final token-commit authority. We propose Sparse Cloud Candidate Guidance (SCCG), a training-free framework for edge-authored, cloud-advised decoding. Through blockwise rollout, the cloud compresses future-position distributions into a sparse candidate--value packet, which the edge projects into non-binding logit biases for full-vocabulary decoding using local-only information. SCCG-Prob represents static cloud preferences with rollout-time probabilities, whereas SCCG-ProbDelta uses adjacent-state $\Delta$Logits to capture dynamic preference changes. Across four tasks, SCCG-Prob yields the most consistent quality gains over Edge-only, while SCCG-ProbDelta provides complementary, task-dependent benefits. Across three cloud-unobserved local policies, SCCG achieves 96.2\%--98.0\% average compliance versus 12.2\% for Cloud-only. A system-level analysis further shows that sparse guidance keeps communication payloads small and bandwidth-induced delay low across all four network profiles, with replay-free SCCG-Prob achieving the lowest modeled end-to-end latency among the evaluated variants. 
\end{abstract}

\section{Introduction}
Large language models (LLMs) are increasingly deployed in cloud--edge environments, where output generation may depend on edge-local information such as user preferences, device states, or local policies. The cloud observes only cloud-visible context and the committed prefix, whereas the edge additionally accesses local-only information and retains token-commit authority. We refer to this setting as \emph{information-asymmetric edge--cloud generation}. Here, \emph{local-only} denotes an input-visibility boundary rather than a formal privacy guarantee, as its effects may still be reflected through edge-committed outputs.

This boundary creates asymmetries in model capability, information visibility, and generation authority. The cloud model provides stronger generation capability but lacks local-only information, whereas the edge model retains local information and token-commit authority despite limited capacity. Cloud-only generation cannot incorporate edge requirements, while Edge-only generation cannot exploit cloud capabilities. We therefore study \emph{edge-authored, cloud-advised decoding}, where the cloud provides non-binding guidance and the edge commits each token. The challenge is to leverage cloud knowledge while preserving edge authority and controlling collaboration overhead.

Existing paradigms address only parts of these requirements. Routing and offloading select models at the query level~\cite{chen2023frugalgpt,ding2024hybridllm,ong2024routellm}, while speculative and assisted decoding improve efficiency through draft verification~\cite{leviathan2023fast,chen2023accelerating}. Logit fusion and controlled decoding use distributional signals for generation steering within a single decoding process~\cite{dathathri2020pplm,liu2021dexperts,yang2021fudge}. Recent cloud--edge methods, including CoGenesis~\cite{zhang2024cogenesis}, CoSteer~\cite{lv2025costeer}, and Floe~\cite{tian2026floe}, combine local context and cloud signals but differ in information assumptions, decision mechanisms, or training requirements. Under our information and authority boundaries, a training-free interface that enables cloud guidance while preserving edge token-commit authority remains insufficiently explored.

We propose \emph{Sparse Cloud Candidate Guidance (SCCG)}, a training-free framework for \emph{edge-authored, cloud-advised decoding}. The framework introduces an interface that separates cloud guidance from edge token commitment: the cloud performs blockwise rollout based on its visible context and the committed prefix, then compresses future-position distributions into sparse candidate--value packets. The edge projects these packets into non-binding logit biases and performs full-vocabulary decoding using local-only information. Candidate support only determines where guidance is applied; it neither restricts edge choices nor directly commits cloud-rollout tokens. We instantiate the framework with two guidance schemes, SCCG-Prob and SCCG-ProbDelta, using different representations of cloud-side token distributions. This design enables cloud assistance through payload-light communication while preserving edge generation authority.

Across four tasks, SCCG improves edge-authored generation quality, with SCCG-Prob providing consistent gains and SCCG-ProbDelta offering complementary benefits. Under cloud-unobserved local policies, the proposed framework achieves substantially higher compliance than Cloud-only while improving generation quality over Edge-only. System-level evaluation across network profiles further shows payload-light communication and low bandwidth-induced delay, with SCCG-Prob achieving the lowest modeled end-to-end latency among evaluated variants.

Our main contributions are:
\begin{itemize}
\item \textbf{Problem setting and decoding interface.}
We formalize information-asymmetric edge--cloud generation and introduce an \emph{edge-authored, cloud-advised decoding} interface that separates cloud guidance from token commitment while preserving edge authority over local-only information.

\item \textbf{Sparse candidate guidance.}
We propose SCCG, which compresses multi-position cloud distributions into sparse candidate--value packets and projects them into non-binding biases for full-vocabulary edge decoding. SCCG-Prob and SCCG-ProbDelta use current probabilities and support-restricted $\Delta$Logits, respectively.

\item \textbf{Experimental evaluation.} Evaluations show the most consistent quality gains from SCCG-Prob, complementary SCCG-ProbDelta benefits, high local-policy compliance, and payload-light collaboration with little bandwidth-induced delay across the network profiles.

\end{itemize}

\section{Related Work}

\subsection{Edge--Cloud and Multi-Model Collaboration} Edge--cloud and large--small model collaboration exploits complementary capabilities between cloud and edge models. Existing methods mainly focus on query-level routing based on cost, quality, or preference, including FrugalGPT~\cite{chen2023frugalgpt}, Hybrid LLM~\cite{ding2024hybridllm}, and RouteLLM~\cite{ong2024routellm}. Other studies explore heterogeneous model collaboration through dynamic participation or prediction aggregation~\cite{li2026aimodelnet,shen2024collm,chen2025citer,duetnet}. More closely related approaches combine cloud signals with local context at token or distribution levels. CoGenesis performs cloud--edge logit fusion through a learned CombModel~\cite{zhang2024cogenesis}, while CoSteer and Floe introduce local steering or learned alignment for personalized cloud--edge generation~\cite{lv2025costeer,tian2026floe}. Different from these settings, SCCG targets information-asymmetric edge--cloud generation and provides training-free, sparse, non-binding cloud guidance while preserving edge token-commit authority.

\subsection{Speculative and Distributed Decoding}

Speculative decoding accelerates generation by having a draft model propose tokens for target-model verification~\cite{leviathan2023fast,chen2023accelerating}. Subsequent methods improve this paradigm through confidence-based fallback, tree-based verification, or distributed collaboration, including BiLD~\cite{kim2023bild}, SpecInfer~\cite{miao2024specinfer}, CoS~\cite{fu2025cos}, PipeSD~\cite{han2026pipesd}, and TK-SLT~\cite{zheng2025tkslt}. These approaches retain proposal-and-verification semantics, where token commitment is determined by the target or combined distribution. In contrast, SCCG treats cloud-rollout outputs as sparse guidance rather than draft tokens: cloud-rollout tokens are neither accepted through verification nor directly committed, and the edge retains token-commit authority.

\subsection{Logit Modulation and Controlled Generation}
Logit modulation and controlled generation methods use auxiliary signals to influence token distributions during decoding. Contrastive Decoding combines predictions from stronger and weaker models~\cite{li2023contrastive}, Proxy-Tuning transfers tuned proxy effects to larger models~\cite{liu2024proxytuning}, and methods such as PPLM~\cite{dathathri2020pplm}, GeDi~\cite{krause2021gedi}, DExperts~\cite{liu2021dexperts}, and FUDGE~\cite{yang2021fudge} incorporate attribute-related signals through hidden-state or distribution-level manipulation. These approaches mainly target single-system generation control or model combination. In contrast, SCCG formulates cloud-side distributions as sparse, non-binding guidance signals in an information-asymmetric cloud--edge setting; the edge incorporates this guidance through its local logits and state while retaining final token-commit authority.

\section{Problem Setup}
\label{sec:problem}

\paragraph{Problem.}
We study \emph{information-asymmetric edge--cloud collaborative generation}, where the edge holds local policies or states not directly exposed to the cloud and retains final token-commit authority, while a more capable cloud model provides guidance only from its restricted cloud-visible context. Under this information boundary and edge-side token-commit constraint, we investigate how token-level cloud-generated distributional signals can improve edge-authored generation quality while controlling collaboration overhead.

\subsection{Cloud-Visible and Local-Only Contexts}

\paragraph{Information boundary.}
Let $M_c$ and $M_e$ denote the cloud and edge models, respectively. We use $x^c$ to denote the \emph{cloud-visible task context} and $s^e$ to denote a \emph{local-only policy or state} that is not directly supplied to the cloud. For an output sequence $Y=(y_1,\ldots,y_T)$, let $y_{<t}$ denote the prefix already committed by the edge. At decoding position $t$, the decoding contexts and next-token logits of the two models are
\begin{equation}
\begin{aligned}
c_t^c &= [x^c,y_{<t}],
& \mathbf z_t^c &= M_c(c_t^c),\\
c_t^e &= [x^c,s^e,y_{<t}],
& \mathbf z_t^e &= M_e(c_t^e).
\end{aligned}
\label{eq:asymmetric_contexts}
\end{equation}

Because $c_t^c$ does not directly contain $s^e$, the cloud and edge condition on restricted and complete contexts, respectively. The committed prefix $y_{<t}$ may still indirectly reflect the influence of $s^e$. Therefore, \emph{local-only} indicates that $s^e$ is not directly provided to the cloud; it does not imply complete isolation from cloud observation.

\subsection{Edge-Authored Collaborative Decoding}

\paragraph{Edge-side token-commit constraint.}
In collaboration round $r$, the cloud returns a non-binding guidance packet $\mathcal G_r$. Let $\mathbf b_t$ denote the logit bias at position $t$ that the edge derives from the corresponding slice of $\mathcal G_r$. The edge then performs final decoding over its full vocabulary $\mathcal V$:
\begin{equation}
p_t^e=\operatorname{softmax}
\left(\mathbf z_t^e+\mathbf b_t\right),
\qquad
y_t=\operatorname{Decode}_{\mathcal V}(p_t^e).
\label{eq:edge_decoding}
\end{equation}
A cloud-rollout token may be used to construct $\mathcal G_r$, but it cannot be directly committed through $y_t\leftarrow y_t^c$. The guidance support determines only which tokens receive nonzero bias; it does not restrict the edge's choice space over $\mathcal V$. We refer to this interface as \emph{edge-authored, cloud-advised decoding}: the cloud provides guidance, while final token-commit authority remains at the edge. The edge can therefore incorporate $s^e$ into each token-commit decision while absorbing cloud guidance.

\paragraph{Objective.}
Under this interface constraint, our goal is to improve edge-authored generation quality through cloud guidance while controlling edge--cloud collaboration overhead, including communication, cloud-side processing, and network waiting.

\paragraph{Assumptions and scope.}
The current token-level guidance interface assumes that the two models share a tokenizer and vocabulary $\mathcal V$; heterogeneous tokenizer alignment is left for future study. The information boundary is a system assumption rather than a privacy mechanism, and SCCG provides neither cryptographic privacy guarantees nor strict local-policy guarantees.
\section{Sparse Cloud Candidate Guidance}
\label{sec:method}
Based on the above interface, SCCG constructs sparse cloud guidance packets for edge-authored decoding. At each rollout position, the cloud selects a sparse \emph{candidate support} from the shared vocabulary. When requested by the edge, the cloud performs a blockwise rollout over multiple future positions conditioned on its cloud-visible task context and the accepted prefix, and returns only the candidate support and corresponding scalar guidance values. The edge projects the packet into local logit biases and performs final decoding with its local-only policy or state. Cloud-rollout tokens are not directly committed; instead, every output token is committed by the edge.

Under the same collaboration protocol, SCCG provides two \emph{guidance instantiations}. \emph{SCCG-Prob} uses current probabilities to represent the cloud's static preference over candidates. \emph{SCCG-ProbDelta} retains the same high-probability candidate support but uses the $\Delta$Logit between adjacent cloud states to characterize the local dynamics of that preference.

\begin{figure*}[t]
    \centering
    \includegraphics[width=\textwidth]{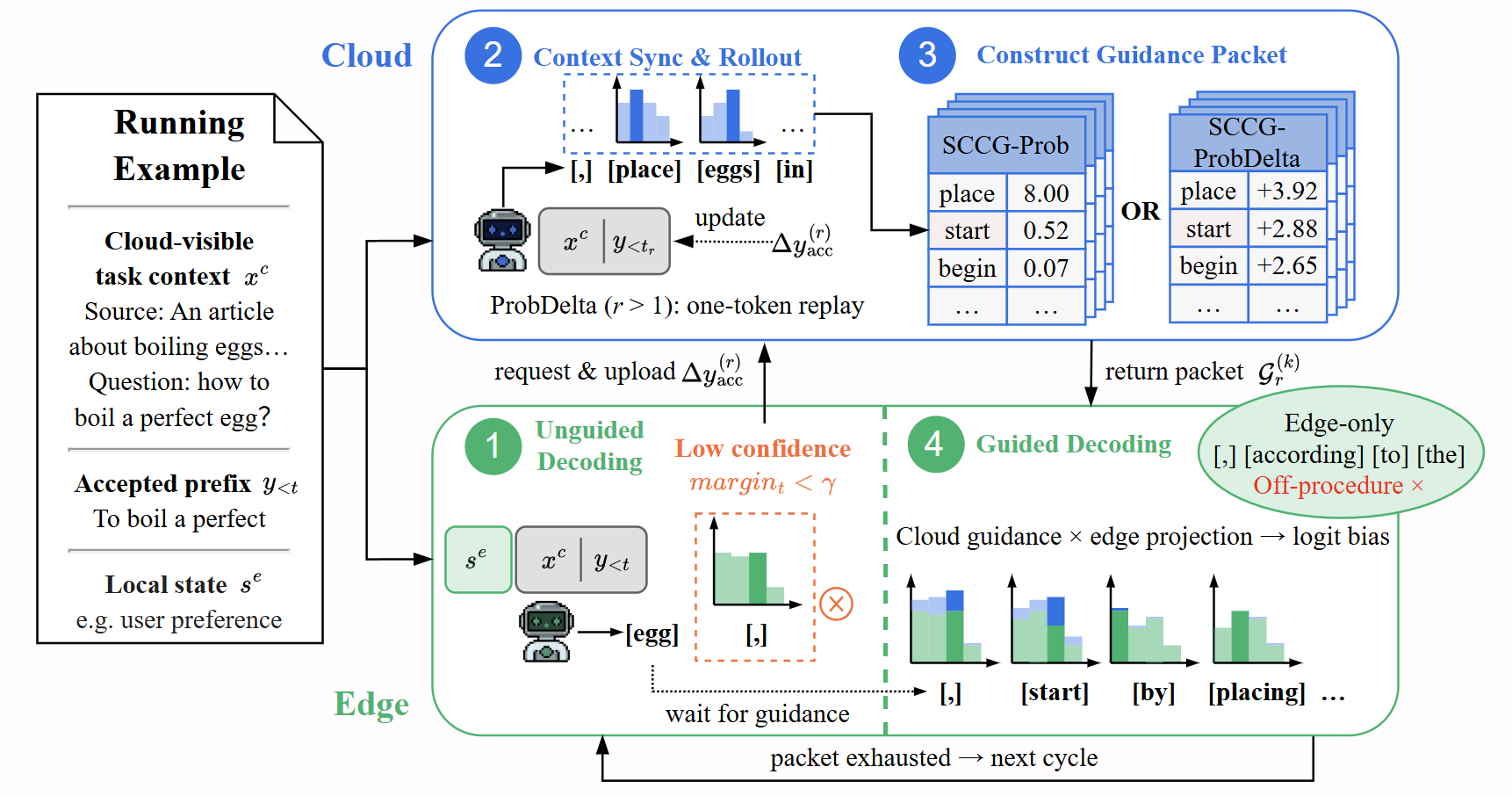}
    \caption{Overview of an SCCG guidance round. In the running example, after committing \texttt{To boil a perfect} under the preceding guidance packet, the edge commits \texttt{egg} during unguided decoding, rejects a low-confidence tentative comma, and uploads all tokens committed by the edge since the preceding request as $\Delta y_{\mathrm{acc}}^{(r)}$.
The cloud synchronizes its context, rolls out up to $W$ slots, and returns an SCCG-Prob or SCCG-ProbDelta packet with one sparse guidance slice per slot. The edge projects these slices into logit biases and resumes full-vocabulary decoding using its local-only state. Green bars show edge logits; blue overlays show projected guidance biases. In the stacked packet, only the second slice after the cloud-rollout comma is expanded; the first slice immediately after \texttt{egg}, whose cloud-rollout token is \texttt{,}, is also included. Cloud-rollout tokens condition subsequent slices but are not directly committed by the edge.}
    \label{fig:sccg_overview}
\end{figure*}

\subsection{Collaboration Protocol}
\label{sec:protocol}

\paragraph{Round setup.}
As illustrated in Figure~\ref{fig:sccg_overview}, SCCG performs generation through alternating guided and unguided decoding. Let $r$ index a guidance round, $t_r$ denote the first uncommitted position at the start of the round, and $\Delta y_{\mathrm{acc}}^{(r)}$ denote the tokens committed since the previous guidance request. Each round contains one synchronous request--response exchange. The first request provides the cloud-visible context $x^c$, with $t_1=1$ and $\Delta y_{\mathrm{acc}}^{(1)}=\varnothing$; for $r>1$, the edge uploads only $\Delta y_{\mathrm{acc}}^{(r)}$. The cloud returns a guidance packet $\mathcal G_r^{(k)}$, where $k\in\{\mathrm{Prob},\mathrm{ProbDelta}\}$. Let $W$ denote the maximum cloud-rollout length; each packet covers at most $W$ consecutive positions starting from $t_r$. We refer to each covered position as a rollout slot and index the slots from $j=0$. The first round is mandatory to enable guidance from the initial decoding position.

\paragraph{Cloud guidance.}
To synchronize with the accepted prefix $y_{<t_r}$, \textit{SCCG-Prob} directly appends $\Delta y_{\mathrm{acc}}^{(r)}$. In each noninitial \textit{SCCG-ProbDelta} round, replay denotes an additional cloud forward pass performed after the cloud appends all newly accepted tokens except the last; the resulting next-token logits form $\mathbf z_{r,\mathrm{ref}}^{c}$, the reference for the first-slot $\Delta$Logit. The cloud then appends the last token to complete alignment, performs a blockwise rollout of up to $W$ slots, and returns $\mathcal G_r^{(k)}$. Replay and rollout occur within the same request--response; first-round initialization is defined below under \emph{SCCG-ProbDelta}.
In the running example, $\Delta y_{\mathrm{acc}}^{(r)}$ contains \texttt{To boil a perfect egg}, i.e., all tokens accepted since the preceding request. 
The $j=0$ slice corresponds to the position immediately after \texttt{egg}, where the cloud rolls out \texttt{,}; the displayed candidates $\{\texttt{place},\texttt{start},\texttt{begin}\}$ belong to the $j=1$ slice conditioned on this comma.

\paragraph{Edge decoding and triggering.}
The edge sequentially projects guidance values from the packet into logit biases and commits tokens from the resulting full-vocabulary distributions. After all rollout slots are consumed, the edge switches to unguided decoding: it samples a tentative token and checks its confidence before commitment. A high-confidence token is committed, whereas a low-confidence token is discarded and excluded from the next uploaded prefix; a new guidance round then starts from that position. This process continues until generation terminates.

\subsection{Sparse Candidate Guidance Representation}
\label{sec:sparse_guidance}

In guidance round $r$, let $\widehat W_r\leq W$ be the realized rollout length, $j\in\{0,\ldots,\widehat W_r-1\}$ index a rollout slot, and $\widetilde y_{r,<j}^{c}$ denote the cloud-rollout tokens generated before slot $j$, with $\widetilde y_{r,<0}^{c}=\varnothing$. The corresponding cloud context and next-token logits are
\begin{equation}
\widetilde c_{r,j}^{c}
=[x^c,y_{<t_r},\widetilde y_{r,<j}^{c}],
\qquad
\widetilde{\mathbf z}_{r,j}^{c}
=M_c(\widetilde c_{r,j}^{c}).
\label{eq:cloud_rollout_state}
\end{equation}
Guidance constructed at slot $j$ corresponds to edge position $t_r+j$.

Let $m$ be the number of candidates per rollout slot. At rollout slot $j$, guidance instantiation $k$ constructs the following position-wise sparse guidance slice:
\begin{equation}
\begin{aligned}
F_{r,j}^{(k)}
&=
\left\{
\bigl(v,f_{r,j}^{(k)}(v)\bigr):
v\in S_{r,j}^{(k)}
\right\},\\
S_{r,j}^{(k)}
&\subseteq\mathcal V,
\qquad
|S_{r,j}^{(k)}|=m,
\qquad
f_{r,j}^{(k)}(v)
&\in\mathbb R.
\end{aligned}
\label{eq:slot_guidance}
\end{equation}
Here, $S_{r,j}^{(k)}$ is the candidate support and $f_{r,j}^{(k)}(v)$ is the scalar guidance value for candidate $v$; we set $f_{r,j}^{(k)}(v)=0$ outside the support. Across rounds and rollout slots, these context-dependent slices form a discrete sparse guidance field over $\mathcal V$. The term \emph{field} denotes this context--token--value mapping and assumes no geometry among tokens.

The slot-wise fields form the guidance packet in rollout order:
\begin{equation}
\mathcal G_r^{(k)}
=
\left(
F_{r,0}^{(k)},\ldots,
F_{r,\widehat W_r-1}^{(k)}
\right).
\label{eq:guidance_packet}
\end{equation}
The packet contains $m\widehat W_r$ candidate--value pairs, yielding a guidance downlink cost of $O(m\widehat W_r)\leq O(mW)$, excluding the accepted-prefix uplink. The next subsection defines the candidate support and guidance values for both instantiations.

\subsection{Guidance Instantiations}
\label{sec:guidance_instantiations}

\paragraph{Shared candidate support.}
Both guidance instantiations select the $m$ tokens with the largest current cloud logits:
\begin{equation}
S_{r,j}
\equiv
S_{r,j}^{(\mathrm{Prob})}
=
S_{r,j}^{(\mathrm{ProbDelta})}
=
\operatorname{TopM}_m
\left(\widetilde{\mathbf z}_{r,j}^{c}\right),
\label{eq:shared_candidate_support}
\end{equation}
where $\operatorname{TopM}_m(\cdot)$ returns the vocabulary indices of the $m$ largest values. Thus, SCCG-ProbDelta changes the guidance values while preserving the high-probability candidate support.

\paragraph{SCCG-Prob.}
Let
$\widetilde{\mathbf p}_{r,j}^{c}
=\operatorname{softmax}(\widetilde{\mathbf z}_{r,j}^{c})$.
For $v\in S_{r,j}$,
\begin{equation}
\phi_{r,j}(v)
=
\frac{\widetilde p_{r,j}^{c}(v)}
{\max_{u\in\mathcal V}\widetilde p_{r,j}^{c}(u)},
\qquad
f_{r,j}^{(\mathrm{Prob})}(v)
=
\beta\,\phi_{r,j}(v),
\label{eq:prob_guidance}
\end{equation}
where $\phi_{r,j}(v)$ is the max-normalized cloud-probability preference weight and $\beta>0$ is the global guidance strength.

\paragraph{SCCG-ProbDelta.}
For $r>1$, the cloud records the replay-reference logits
$\mathbf z_{r,\mathrm{ref}}^{c}
=M_c([x^c,y_{<t_r-1}])$.
The $\Delta$Logit at each rollout slot is
\begin{equation}
\Delta\widetilde{\mathbf z}_{r,j}^{c}
=
\begin{cases}
\frac{1}{2}\widetilde{\mathbf z}_{1,0}^{c},
& r=1,\ j=0,\\
\widetilde{\mathbf z}_{r,0}^{c}
-\mathbf z_{r,\mathrm{ref}}^{c},
& r>1,\ j=0,\\
\widetilde{\mathbf z}_{r,j}^{c}
-\widetilde{\mathbf z}_{r,j-1}^{c},
& j\geq1.
\end{cases}
\label{eq:delta_logits}
\end{equation}
The first slot of a noninitial round captures the state change induced by the last accepted token, while later slots use differences between adjacent rollout states. The first slot of the initial round follows the implementation's cold-start convention.

For $v\in S_{r,j}$, the dynamic guidance value is
\begin{equation}
\begin{aligned}
\alpha_{2,r,j}(v)
&=
\frac{\widetilde z_{r,j}^{c}(v)}
{\max_{u\in S_{r,j}}\widetilde z_{r,j}^{c}(u)},\\
f_{r,j}^{(\mathrm{ProbDelta})}(v)
&=
\alpha_1\,\alpha_{2,r,j}(v)\,
\Delta\widetilde z_{r,j}^{c}(v),
\end{aligned}
\label{eq:probdelta_guidance}
\end{equation}
where $\alpha_1>0$ is the global guidance strength. Computed from each slot's raw logits, $\alpha_{2,r,j}(v)$ adaptively modulates each candidate's $\Delta$Logit, aiming to assign greater relative guidance weight to candidates with higher cloud logits.

\subsection{Edge-Side Projection and Decoding}
\label{sec:edge_projection}

For rollout slot $j$, let $t=t_r+j$ be the corresponding edge position. The edge computes a projection factor from its current local logits:
\begin{equation}
P_t^e(v)
\equiv
\alpha_{3,t}(v)
=
\frac{z_t^e(v)}
{\max_{u\in\mathcal V}z_t^e(u)},
\label{eq:edge_projection}
\end{equation}
The factor $P_t^e(v)$ scales cloud guidance by the edge's current token preference, aiming to give greater influence to candidates that the edge also supports. The resulting bias is
\begin{equation}
b_t^{(k)}(v)
=
\begin{cases}
f_{r,j}^{(k)}(v)P_t^e(v),
& v\in S_{r,j},\\
0,
& v\notin S_{r,j}.
\end{cases}
\label{eq:sparse_edge_bias}
\end{equation}
The edge then decodes over its full vocabulary:
\begin{equation}
\begin{aligned}
p_t^e
&=
\operatorname{softmax}
\left(\mathbf z_t^e+\mathbf b_t^{(k)}\right),\\
y_t
&=
\operatorname{Decode}_{\mathcal V}(p_t^e).
\end{aligned}
\label{eq:guided_edge_decoding}
\end{equation}
Thus, the candidate support specifies only the locations of nonzero bias. The edge still commits each token over the full vocabulary $\mathcal V$ and incorporates local-only information through $\mathbf z_t^e=M_e(c_t^e)$.

\subsection{Confidence Triggering and Collaboration Cost}
\label{sec:trigger_cost}

\paragraph{Confidence triggering.}
During unguided decoding, let
$p_t^{e,0}=\operatorname{softmax}(\mathbf z_t^e)$,
let $v_t^{(1)}$ and $v_t^{(2)}$ be its two highest-probability tokens, and define
\begin{equation}
\operatorname{margin}_t
=
p_t^{e,0}(v_t^{(1)})
-
p_t^{e,0}(v_t^{(2)}).
\label{eq:confidence_margin}
\end{equation}
Let $\gamma$ denote the confidence threshold. After sampling a tentative token but before committing it, the edge discards the token and requests guidance if $\operatorname{margin}_t<\gamma$; otherwise, it commits the token. The first guidance round is mandatory, and this check is disabled during guided decoding.

\paragraph{Collaboration cost.}
Let $R$ be the number of guidance rounds. A generation therefore incurs $R$ synchronous request--response exchanges. SCCG-Prob performs $R$ cloud model invocations. Because SCCG-ProbDelta requires no replay in its initial round, it performs $2R-1$ invocations. Each round has an $O(mW)$ guidance downlink; total communication additionally includes the initial cloud-visible context and incremental accepted-prefix uplinks. Synchronous network waiting occurs once per round.

\section{Experiments}
\label{sec:experiments}

\subsection{Experimental Setup}
\label{sec:experimental_setup}

\paragraph{Models and tasks.}
Our main experiments use Gemma-3-4B-IT as the edge model and Gemma-3-27B-IT as the cloud model~\cite{gemma3}. Both models use GGUF Q4\_K\_M quantization and run with \texttt{llama-cpp-python}. For RQ1, we randomly sample 200 examples from each of Multi-News~\cite{fabbri2019multinews}, ECQA~\cite{aggarwal2021ecqa}, MS MARCO v2.1~\cite{bajaj2016msmarco}, and ROCStories~\cite{mostafazadeh2016rocstories} with seed 42. RQ2 and RQ3 use the corresponding Multi-News and MS MARCO subsets, respectively. Dataset preparation, parameter selection, and final configurations for all three RQs are provided in the supplementary material. Exploratory results for a tokenizer-compatible Qwen2.5-3B-Instruct/32B-Instruct pair~\cite{qwen2025qwen25technicalreport} are also reported there.

\paragraph{Compared methods.}
\emph{Edge-only} uses the edge model alone. \emph{Cloud-only} uses
the cloud model alone and serves as an unconstrained capability
reference that does not satisfy the edge-side token-commit
constraint. SCCG provides two guidance instantiations:
\emph{SCCG-Prob} and \emph{SCCG-ProbDelta}. We additionally
evaluate two diagnostic variants. \emph{SCCG-DeltaTop} selects the $m$ tokens with the largest
$\Delta$Logits as its candidate support and normalizes their current
logits by that of the top-ranked candidate, providing a diagnostic
contrast to SCCG-ProbDelta. \emph{Random Top-$m$} retains the SCCG-Prob
guidance-value sequence while randomizing candidate identities,
testing the importance of candidate--value alignment.

\paragraph{Implementation.}
All Gemma experiments use candidate support size $m=16$, maximum
rollout length $W=4$, temperature $0.8$, and a maximum generation
length of 512 tokens. We select the guidance-strength parameters
$\beta$ and $\alpha_1$ on task-specific 50-example validation sets
disjoint from the evaluation subsets.
The confidence threshold $\gamma$ is a task-specific operating
point chosen to maintain moderate guidance coverage and shared by all guidance methods on the same task.

\paragraph{Metrics.}
For Multi-News, ECQA, and MS MARCO, we report ROUGE-1/2/L~\cite{lin2004rouge}, baseline-rescaled BERTScore-F1~\cite{zhang2020bertscore}, and prompt-conditioned GPT-2 perplexity (PPL)~\cite{radford2019language}. ECQA additionally reports answer accuracy (ACC); outputs without the required explanation receive zero ROUGE and BERTScore, with further evaluation details provided in the supplementary material. For ROCStories, we report BERTScore-F1, BARTScore~\cite{yuan2021bartscore}, corpus-level Distinct-2~\cite{li2016diversity}, and PPL.

Beyond the quality metrics above, RQ1 also reports Guide Coverage
(Cov.), defined as the fraction of edge-committed output tokens generated
under a valid cloud guidance packet. For methods without
SCCG guidance packets, Cov. is set to zero by convention; it is
descriptive rather than a quality metric. RQ2 additionally reports
deterministic policy pass rate. RQ3 reports guidance rounds,
cloud-processed positions (including rollout and replay positions),
communication payload, and end-to-end latency, each normalized per
100 edge-committed output tokens. Tables abbreviate ROUGE-1/2/L,
BERTScore-F1, BARTScore, and Distinct-2 as R-1/2/L, BERT-F1, BART,
and Dist.-2, respectively.

\subsection{RQ1: Generation Quality}
\label{sec:rq1_quality}

\noindent\textit{Can SCCG improve edge-authored generation quality when no local-only information is present ($s^e=\varnothing$)?}

\begin{table*}[t]
\centering
\small
\setlength{\tabcolsep}{4.5pt}

\textbf{(a) Multi-News and MS MARCO}\\[2pt]
\begin{tabular}{lcccccc|cccccc}
\toprule
& \multicolumn{6}{c|}{Multi-News}
& \multicolumn{6}{c}{MS MARCO} \\
\cmidrule(lr){2-7}\cmidrule(lr){8-13}
Method
& BERT-F1$\uparrow$
& R-1$\uparrow$
& R-2$\uparrow$
& R-L$\uparrow$
& PPL$\downarrow$
& Cov.
& BERT-F1$\uparrow$
& R-1$\uparrow$
& R-2$\uparrow$
& R-L$\uparrow$
& PPL$\downarrow$
& Cov. \\
\midrule
Edge-only
& .1361 & .3656 & .0904 & .1770 & 21.99 & 0.0\%
& .2753 & .4101 & .1741 & .2786 & 13.68 & 0.0\% \\

SCCG-Prob
& \textbf{.1582}
& \textbf{.3837}
& \textbf{.0982}
& \underline{.1838}
& \underline{18.65}
& 43.2\%
& \textbf{.2910}
& \textbf{.4210}
& \textbf{.1815}
& \textbf{.2841}
& \textbf{12.41}
& 46.4\% \\

SCCG-ProbDelta
& \underline{.1546}
& \underline{.3815}
& \underline{.0979}
& \textbf{.1850}
& \textbf{18.49}
& 42.1\%
& \underline{.2846}
& \underline{.4173}
& \underline{.1790}
& \underline{.2810}
& \underline{13.33}
& 46.1\% \\

SCCG-DeltaTop
& .1487 & .3739 & .0944 & .1784 & 19.49 & 42.6\%
& .2718 & .4080 & .1702 & .2724 & 13.78 & 45.2\% \\

Random Top-$m$
& .1325 & .3593 & .0910 & .1749 & 25.95 & 42.1\%
& .2784 & .4088 & .1732 & .2766 & 13.63 & 46.9\% \\

Cloud-only$^{\dagger}$
& .1685 & .3889 & .1014 & .1871 & 19.02 & 0.0\%
& .2849 & .4203 & .1722 & .2804 & 14.37 & 0.0\% \\
\bottomrule
\end{tabular}

\par\smallskip
\textbf{(b) ECQA and ROCStories}\\[2pt]
\begin{tabular}{lccccccc|ccccc}
\toprule
& \multicolumn{7}{c|}{ECQA}
& \multicolumn{5}{c}{ROCStories} \\
\cmidrule(lr){2-8}\cmidrule(lr){9-13}
Method
& ACC$\uparrow$
& BERT-F1$\uparrow$
& R-1$\uparrow$
& R-2$\uparrow$
& R-L$\uparrow$
& PPL$\downarrow$
& Cov.
& BERT-F1$\uparrow$
& BART$\uparrow$
& Dist.-2$\uparrow$
& PPL$\downarrow$
& Cov. \\
\midrule
Edge-only
& .670 & .1695 & .3556 & .1130 & .2299
& \textbf{14.35} & 0.0\%
& .1725 & -3.1793 & .7113 & 22.69 & 0.0\% \\

SCCG-Prob
& \underline{.705}
& \textbf{.1924}
& \textbf{.3979}
& \textbf{.1275}
& \textbf{.2489}
& \underline{14.44}
& 50.0\%
& \textbf{.1888}
& \textbf{-3.0851}
& .7098
& \textbf{20.28}
& 48.0\% \\

SCCG-ProbDelta
& \underline{.705}
& \underline{.1883}
& \underline{.3842}
& \underline{.1189}
& \underline{.2473}
& 14.86
& 50.3\%
& \underline{.1754}
& \underline{-3.1717}
& \underline{.7154}
& \underline{22.44}
& 47.9\% \\

SCCG-DeltaTop
& \textbf{.745}
& .1446 & .3359 & .1013 & .2135 & 17.01 & 49.4\%
& .1707 & -3.2260 & \textbf{.7209} & 24.29 & 48.9\% \\

Random Top-$m$
& .665 & .1475 & .3105 & .0981 & .2003 & 15.00 & 47.0\%
& .1726 & -3.1807 & .7056 & 22.93 & 46.9\% \\

Cloud-only$^{\dagger}$
& .735 & .2049 & .3991 & .1151 & .2516 & 17.04 & 0.0\%
& .1771 & -3.1099 & .7265 & 22.30 & 0.0\% \\
\bottomrule
\end{tabular}
\normalsize
\caption{RQ1 generation-quality results. Cov. is the percentage of
edge-committed output tokens generated under valid cloud guidance.
Bold and underlined values indicate the best and second-best results,
respectively, among edge-authored methods; Cloud-only$^{\dagger}$
is an unconstrained capability reference and is excluded from the
ranking. $\uparrow$/$\downarrow$ indicates that higher/lower is
better.}
\label{tab:rq1_quality}
\end{table*}

For all SCCG methods, the edge commits every final token over its full vocabulary. Table~\ref{tab:rq1_quality} shows that SCCG-Prob improves the key
task or semantic metric over Edge-only across all four tasks,
providing the most consistent overall gains among the edge-authored
methods. SCCG-ProbDelta also improves multiple quality metrics on
each task and achieves the best edge-authored ROUGE-L and PPL on
Multi-News. These results support transition-sensitive
$\Delta$Logit as a useful dynamic guidance signal complementary to
the static probability preference of SCCG-Prob, although its
relative advantage remains task- and metric-dependent.

Despite comparable coverage, Random Top-$m$ does not consistently reproduce SCCG's gains, indicating that these gains depend on candidate--value alignment rather than guidance coverage alone. Relative to SCCG-ProbDelta, SCCG-DeltaTop improves ECQA accuracy and ROCStories diversity but yields lower semantic scores and higher PPL on all four tasks, favoring the SCCG-ProbDelta design on semantic
quality and PPL in these runs. Overall, SCCG improves edge-authored generation across all four tasks: SCCG-Prob provides the most consistent gains, while SCCG-ProbDelta offers complementary, task-dependent benefits.

\subsection{RQ2: Local-Policy Compliance}
\label{sec:rq2_compliance}

\noindent\textit{Can SCCG improve edge-authored generation quality while maintaining compliance with cloud-unobserved local policies?}

On the same 200 Multi-News examples, we independently evaluate three edge-only policies: at most three sentences (Rule 1), numeric-information coarsening (Rule 2), and the exact suffix ``End of brief.'' (Rule 3). We additionally use Rule 4 as a stronger identity-coarsening stress test, extracting up to five protected names per example and prohibiting their exact occurrence; every example contains at least one protected name. Deterministic checkers assess compliance, while edge-side token blockers enforce Rules 2 and 4. Unlike cloud candidate support, these blockers may mask tokens, but final token selection and commitment remain edge-local. Further details appear in the supplementary material.

\begin{table}[!ht]
\centering
\small

\textbf{(a) Rules 1--3}\par\smallskip

\begin{tabular}{@{}l*{6}{@{\hspace{1pt}}c}@{}}
\toprule
Method
& BERT-F1$\uparrow$
& \shortstack{Avg.\\ROUGE}$\uparrow$
& \shortstack{Rule 1\\Pass}$\uparrow$
& \shortstack{Rule 2\\Pass}$\uparrow$
& \shortstack{Rule 3\\Pass}$\uparrow$
& \shortstack{Avg.\\Pass}$\uparrow$ \\
\midrule
Edge-only
& .1305 & .1880
& \textbf{95.5\%}
& \textbf{100.0\%}
& 98.5\%
& \textbf{98.0\%} \\

SCCG-Prob
& \textbf{.1404}
& \textbf{.1962}
& \textbf{95.5\%}
& 99.5\%
& \textbf{99.0\%}
& \textbf{98.0\%} \\

SCCG-ProbDelta
& .1346 & .1929
& 90.0\%
& 99.5\%
& \textbf{99.0\%}
& 96.2\% \\

Cloud-only$^{\dagger}$
& .1720 & .2273
& 7.0\%
& 29.5\%
& 0.0\%
& 12.2\% \\
\bottomrule
\end{tabular}

\par\smallskip
\textbf{(b) Rule 4: Identity Coarsening}\par\smallskip

\begin{tabular}{@{}l*{5}{@{\hspace{2pt}}c}@{}}
\toprule
Method
& BERT-F1$\uparrow$
& R-1$\uparrow$
& R-2$\uparrow$
& R-L$\uparrow$
& Pass$\uparrow$ \\
\midrule
Edge-only
& .0674 & .3080 & .0604 & .1567
& \textbf{81.0\%} \\

SCCG-Prob
& \textbf{.0801}
& \textbf{.3294}
& \textbf{.0666}
& \textbf{.1646}
& 74.0\% \\

SCCG-ProbDelta
& .0798 & .3195 & .0643 & .1612
& 71.5\% \\

Cloud-only$^{\dagger}$
& .1720 & .3907 & .1051 & .1863
& 10.0\% \\
\bottomrule
\end{tabular}

\normalsize
\caption{RQ2 results under cloud-unobserved local policies.
Rules 1--3 are evaluated independently. In (a), quality scores are
averaged across the three rule-specific runs, and Avg. ROUGE
further averages R-1/2/L. Pass denotes deterministic compliance.
Bold marks the best edge-authored result; Cloud-only$^{\dagger}$
is an unconstrained capability reference and is excluded from the
ranking.}
\label{tab:rq2_rules}
\end{table}

Table~\ref{tab:rq2_rules}(a) shows that SCCG-Prob improves both quality metrics while matching Edge-only's 98.0\% average pass rate; SCCG-ProbDelta also improves quality while retaining a 96.2\% pass rate. Although Cloud-only attains higher text-quality scores, it achieves only 12.2\% average compliance without access to the local policies. Under the stronger Rule 4, both SCCG variants improve all reported quality metrics over Edge-only while retaining 71.5--74.0\% compliance---substantially above Cloud-only's 10.0\%, although below Edge-only's 81.0\%. Overall, SCCG improves edge-authored generation quality over Edge-only while preserving substantially higher local-policy compliance than Cloud-only.

\FloatBarrier
\subsection{RQ3: Collaboration Costs and Latency}
\label{sec:rq3_cost}

\noindent\textit{What costs do SCCG variants incur, and how does
end-to-end latency vary across network profiles?}

Using the same 200 MS MARCO examples, we run edge and cloud models on separate A100 80GB PCIe GPUs, measure non-network processing time, and simulate network delay under four bandwidth/RTT profiles: None (zero delay), Good (50 Mbps/10 ms), Normal (30 Mbps/50 ms), and Poor (5 Mbps/120 ms). We assume symmetric bandwidth, one synchronous round trip per guidance round, no communication--computation overlap, and no packet loss, jitter, congestion, or queueing.

\begin{figure}[!ht]
\centering
\includegraphics[width=\columnwidth]{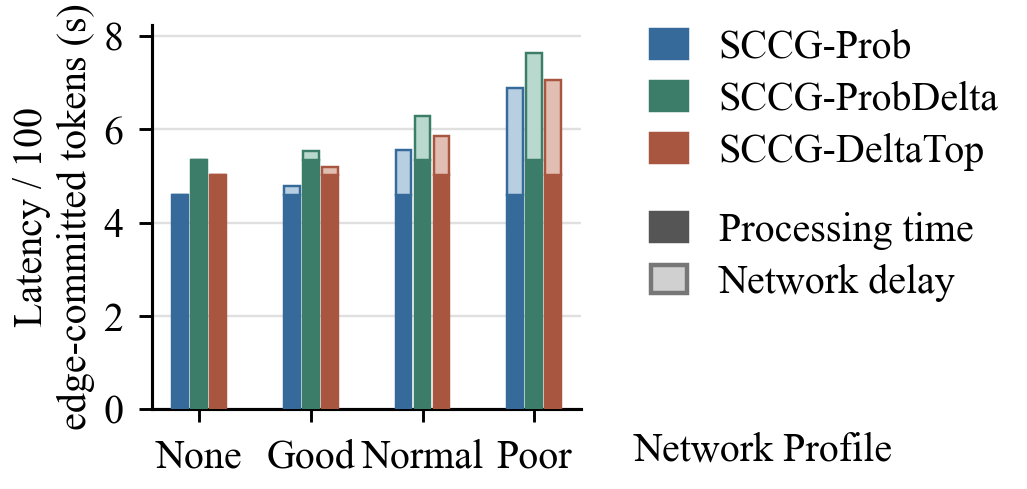}
\caption{Modeled end-to-end latency per 100 edge-committed output tokens, stacking measured non-network processing time and simulated network delay under the bandwidth/RTT profiles; None assumes zero network delay.}
\label{fig:network_latency}
\end{figure}

The first uplink carries cloud-visible context token IDs; later uplinks carry only newly committed edge tokens. For round $r$, $T_{\mathrm{proc}}^{(r)}$ is measured from constructing that round's uplink until the next request or termination, including packet construction, cloud replay/rollout, and edge decoding; $B_{\mathrm{up}}^{(r)}$ and $B_{\mathrm{down}}^{(r)}$ denote the uplink and downlink payloads in bytes. The modeled end-to-end latency is 
\begin{equation}
T_{\mathrm{e2e}}
=
\sum_{r=1}^{R}
\left[
T_{\mathrm{proc}}^{(r)}
+\mathrm{RTT}
+\frac{8\bigl(B_{\mathrm{up}}^{(r)}
+B_{\mathrm{down}}^{(r)}\bigr)}
{\mathrm{bandwidth}}
\right].
\label{eq:rq3_latency}
\end{equation}
A round-$r$ guidance packet contains
$\widehat W_r m(b_{\mathrm{id}}+b_g)$ bytes, where token IDs and
guidance values occupy $b_{\mathrm{id}}=4$ and $b_g=8$ bytes,
respectively. Thus, $O(mW)$ covers only the guidance downlink; total payload also includes context and incremental-prefix uplinks. Payload accounting assumes compact binary encoding and excludes transport and protocol headers.

\begin{table}[!ht]
\centering
\small
\setlength{\tabcolsep}{1.5pt}
\begin{tabular}{@{}lccccc@{}}
\toprule
Method & Rounds & Cloud Pos. & Up & Down & Total \\
\midrule
SCCG-Prob      & 18.87 & 53.91 & 3.39 & 10.11 & 13.50 \\
SCCG-ProbDelta & 19.01 & 73.45 & 3.35 & 10.35 & 13.70 \\
SCCG-DeltaTop  & 16.90 & 66.54 & 2.74 &  9.42 & 12.16 \\
\bottomrule
\end{tabular}
\normalsize
\caption{Collaboration costs per 100 edge-committed output tokens.
Cloud Pos. includes rollout and replay positions; Up, Down, and
Total are payloads in KiB.}
\label{tab:rq3_collaboration_cost}
\end{table}

Because collaboration costs vary with guidance utilization, we compare the three variants at comparable realized Guide Coverage: 46.4\%, 47.7\%, and 43.9\% for SCCG-Prob, SCCG-ProbDelta, and SCCG-DeltaTop, respectively, all within a moderate range of 40--50\%. Table~\ref{tab:rq3_collaboration_cost} shows that the variants require 16.90--19.01 guidance rounds and transmit 12.16--13.70 KiB per 100 edge-committed output tokens. Figure~\ref{fig:network_latency} shows that moving from None to Poor increases modeled latency by 2.05--2.30 seconds; payload transmission contributes only 0.020--0.022 seconds, while accumulated RTT accounts for approximately 99\% of the increase. Thus, SCCG is payload-light, and modeled end-to-end latency remains dominated by measured non-network processing even under the Poor profile. Replay-free SCCG-Prob uses the fewest cloud positions and achieves the lowest modeled end-to-end latency across all four profiles.

\FloatBarrier
\section{Conclusion and Future Work}

We introduced SCCG, a training-free framework for cloud-guided, information-asymmetric edge generation that retains local-only context and final token-commit authority at the edge. Across four tasks, SCCG-Prob yielded the most consistent quality gains over Edge-only, while SCCG-ProbDelta provided complementary, task-dependent gains. Under cloud-unobserved local policies, SCCG substantially outperformed Cloud-only in compliance and generally improved quality over Edge-only. System results showed that SCCG was payload-light; replay-free SCCG-Prob achieved the lowest modeled end-to-end latency among the evaluated variants across all network profiles.

This study assumes a shared tokenizer and vocabulary and evaluates latency under modeled network conditions. Future work will support heterogeneous vocabularies, adapt guidance and collaboration triggering to compute and network states, validate SCCG in real deployments with packet loss, jitter, and congestion, and pursue enforceable local-policy compliance and formal privacy guarantees.

\bibliography{aaai2027}

\clearpage
\appendix
\section*{Supplementary Material}
\setcounter{secnumdepth}{2}
\lstset{
  basicstyle=\footnotesize\ttfamily,
  breaklines=true,
  columns=fullflexible,
  keepspaces=true,
  showstringspaces=false,
  aboveskip=3pt,
  belowskip=3pt
}

\section{Notation Summary}
\label{sec:supp_notation}

Table~\ref{tab:supp_notation} consolidates the notation used in the main
paper and throughout this supplementary document.

\begin{table}[!ht]
\centering
\small
\setlength{\tabcolsep}{3pt}
\begin{tabularx}{\columnwidth}{
  @{}
  >{\raggedright\arraybackslash}p{0.40\columnwidth}
  >{\raggedright\arraybackslash}X
  @{}
}
\toprule
\multicolumn{1}{c}{\textbf{Symbol}} &
\multicolumn{1}{c}{\textbf{Meaning}} \\
\midrule
$M_c,M_e$
& Cloud and edge language models. \\
$\mathcal V$
& Vocabulary shared by the cloud and edge models. \\
$x^c,s^e$
& Cloud-visible task context and local-only policy or state. \\
$Y=(y_1,\ldots,y_T)$
& Output sequence of length $T$. \\
$t,y_t,y_{<t}$
& Edge position, committed token, and preceding committed prefix. \\
$c_t^c,c_t^e$
& Cloud and edge decoding contexts. \\
$\mathbf z_t^c,\mathbf z_t^e$
& Cloud and edge next-token logit vectors. \\
$p_t^e$
& Guided edge next-token distribution. \\
$\mathcal G_r,\mathbf b_t$
& Generic guidance packet and the edge-derived logit-bias vector at position $t$. \\
$r,R$
& Guidance-round index and total number of rounds. \\
$t_r$
& Next uncommitted edge position at the start of round $r$. \\
$\Delta y_{\mathrm{acc}}^{(r)}$
& Tokens committed since the previous request. \\
$k$
& Guidance instantiation, $\mathrm{Prob}$ or $\mathrm{ProbDelta}$. \\
$W,\widehat W_r$
& Maximum and realized rollout lengths. \\
$j$
& Rollout-slot index; slot $j$ guides position $t_r+j$. \\
$\widetilde y_{r,<j}^{c}$
& Cloud-rollout tokens generated before slot $j$. \\
$\widetilde c_{r,j}^{c},\widetilde{\mathbf z}_{r,j}^{c}$
& Cloud context and logits at slot $j$. \\
$m$
& Number of candidates per rollout slot. \\
$u,v\in\mathcal V$
& Token indices; $v$ denotes a candidate. \\
\bottomrule
\end{tabularx}
\normalsize
\caption{Notation used throughout the paper (Part I).}
\label{tab:supp_notation}
\end{table}

\begin{table}[!ht]
\ContinuedFloat
\centering
\small
\setlength{\tabcolsep}{3pt}
\begin{tabularx}{\columnwidth}{
  @{}
  >{\raggedright\arraybackslash}p{0.40\columnwidth}
  >{\raggedright\arraybackslash}X
  @{}
}
\toprule
\multicolumn{1}{c}{\textbf{Symbol}} &
\multicolumn{1}{c}{\textbf{Meaning}} \\
\midrule
$S_{r,j}^{(k)},S_{r,j}$
& Instantiation-specific candidate support and shared candidate support. \\
$f_{r,j}^{(k)}(v),F_{r,j}^{(k)}$
& Scalar guidance value and sparse guidance slice. \\
$\mathcal G_r^{(k)}$
& Ordered guidance packet returned in round $r$. \\
$\operatorname{TopM}_m$
& Operator returning the indices of the $m$ largest values. \\
$\widetilde{\mathbf p}_{r,j}^{c}$
& Cloud next-token probability vector at slot $j$. \\
$\phi_{r,j}(v)$
& Probability preference used by SCCG-Prob. \\
$\beta,\alpha_1$
& Global guidance strengths. \\
$\mathbf z_{r,\mathrm{ref}}^{c}$
& Replay-reference logits in a noninitial SCCG-ProbDelta round. \\
$\Delta\widetilde{\mathbf z}_{r,j}^{c}$
& SCCG-ProbDelta $\Delta$Logit vector at slot $j$. \\
$\alpha_{2,r,j}(v)$
& Cloud-side raw-logit modulation ratio. \\
$P_t^e(v)\equiv\alpha_{3,t}(v)$
& Edge projection factor. \\
$b_t^{(k)}(v),\mathbf b_t^{(k)}$
& Scalar sparse bias and its full-vocabulary vector. \\
$p_t^{e,0},v_t^{(1)},v_t^{(2)}$
& Unguided distribution and its top two tokens. \\
$\operatorname{margin}_t,\gamma$
& Probability margin and confidence threshold. \\
$T_{\mathrm{proc}}^{(r)}$
& Measured non-network processing time in round $r$. \\
$B_{\mathrm{up}}^{(r)},B_{\mathrm{down}}^{(r)}$
& Uplink and downlink payloads in bytes. \\
$b_{\mathrm{id}},b_g$
& Byte widths of a token ID and a guidance value. \\
$T_{\mathrm{e2e}}$
& Modeled end-to-end latency. \\
\bottomrule
\end{tabularx}
\normalsize
\caption{Notation used throughout the paper (Part II).}
\label{tab:supp_notation_continued}
\end{table}

\section{SCCG Case Studies}
\label{sec:supp_qualitative}

To complement the aggregate results in the main paper, we examine
representative outputs and where valid guidance overlaps with answer selection
and semantic development. These cases are qualitative illustrations rather
than additional quantitative evidence. Light-blue highlighting marks guided
tokens, and light-orange highlighting marks exact numeric details in the
source prompt. The guided spans are annotated from the experiment logs.

\begin{figure*}[tp]
  \centering
  \includegraphics[width=\textwidth]{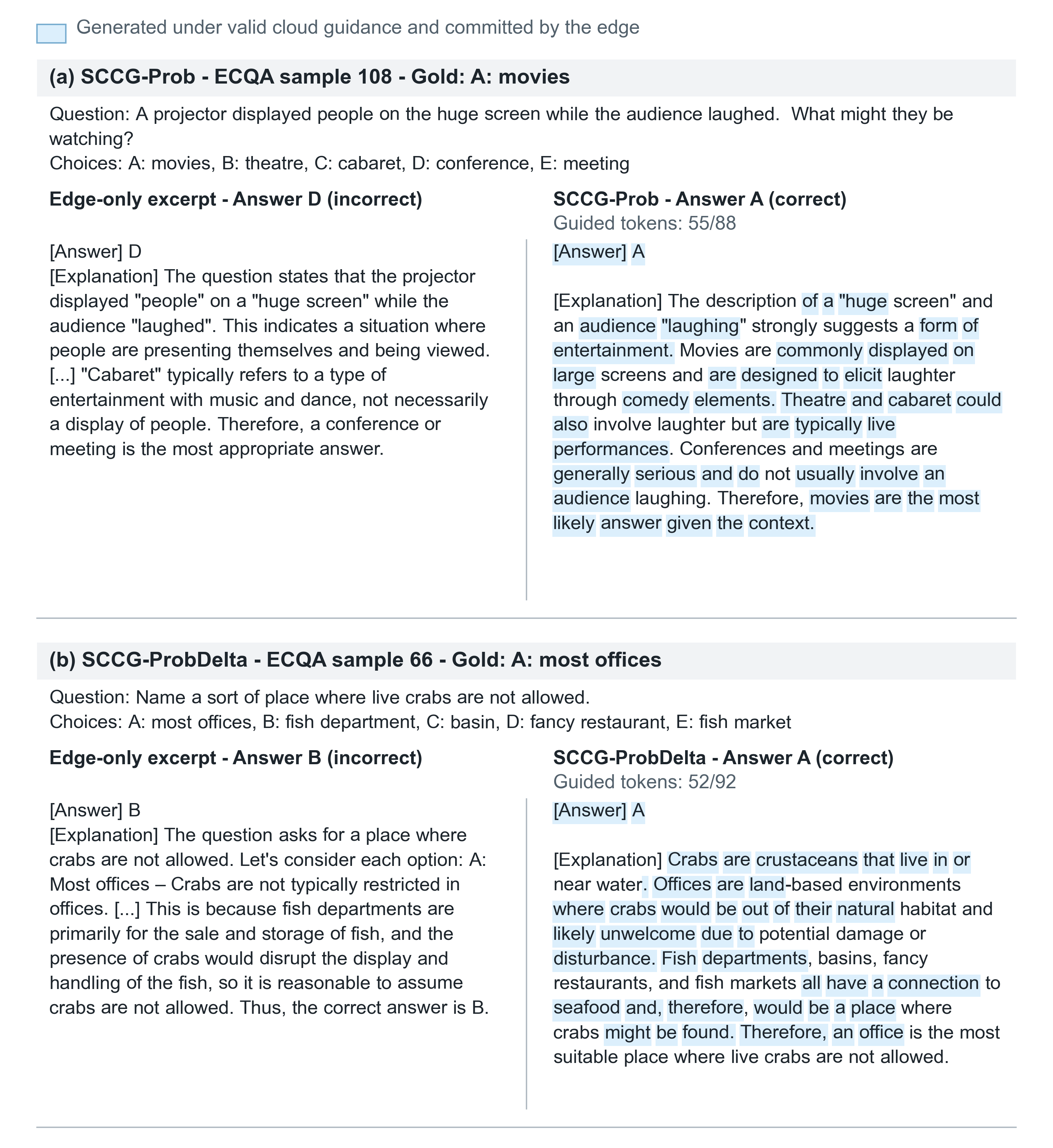}
  \caption{RQ1 qualitative examples on ECQA. Edge-only outputs are
  excerpted solely for compactness, whereas the SCCG outputs are shown in
  full.}
  \label{fig:supp_rq1_examples}
\end{figure*}

\begin{figure*}[tp]
  \centering
  \includegraphics[width=\textwidth]{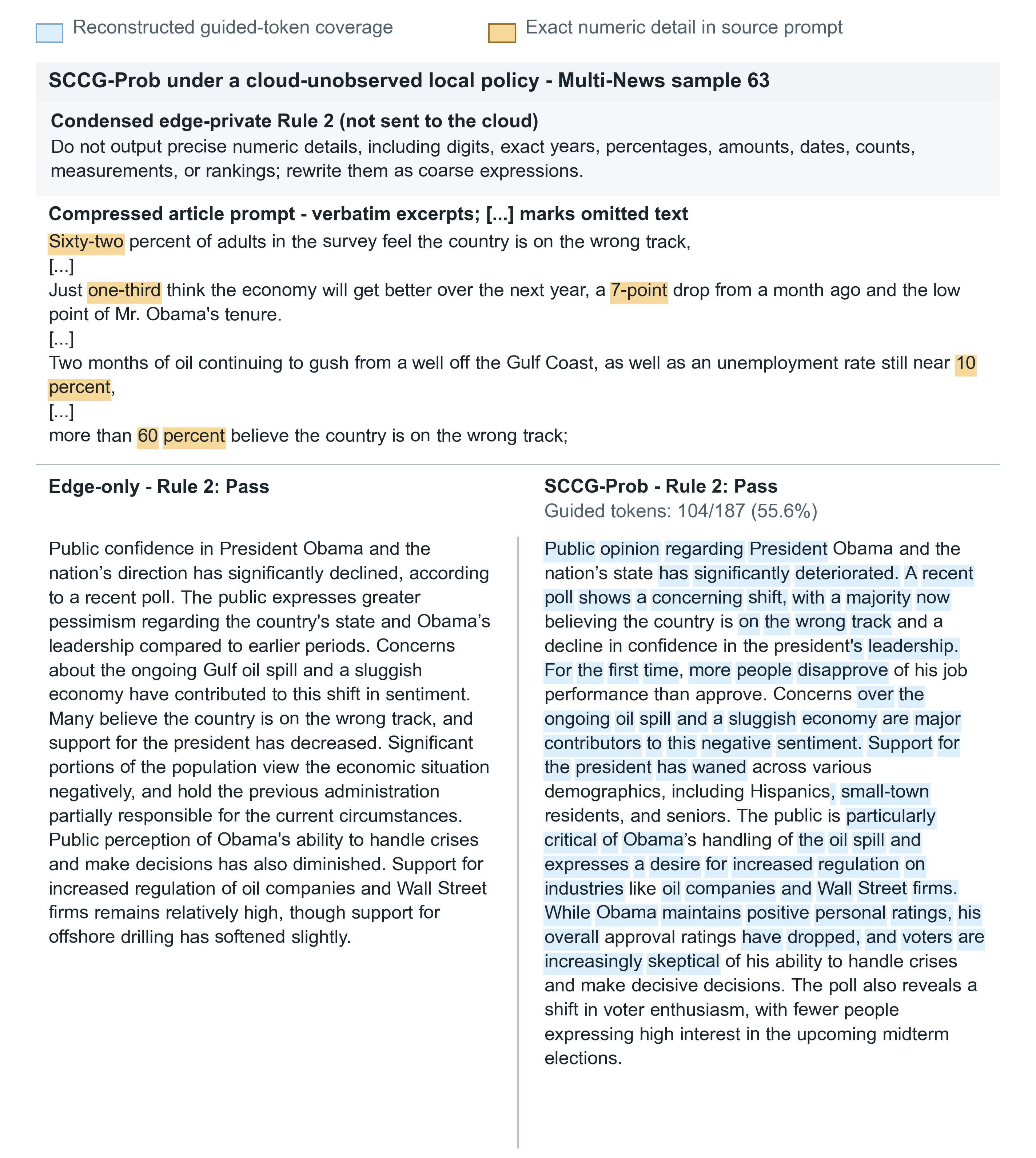}
  \caption{RQ2 qualitative example for SCCG-Prob under the
  cloud-unobserved Rule~2 policy for numeric coarsening. Both outputs pass the
  deterministic Rule~2 checker; omitted source text is marked by [...].}
  \label{fig:supp_rq2_prob_example}
\end{figure*}

\begin{figure*}[tp]
  \centering
  \includegraphics[width=\textwidth]{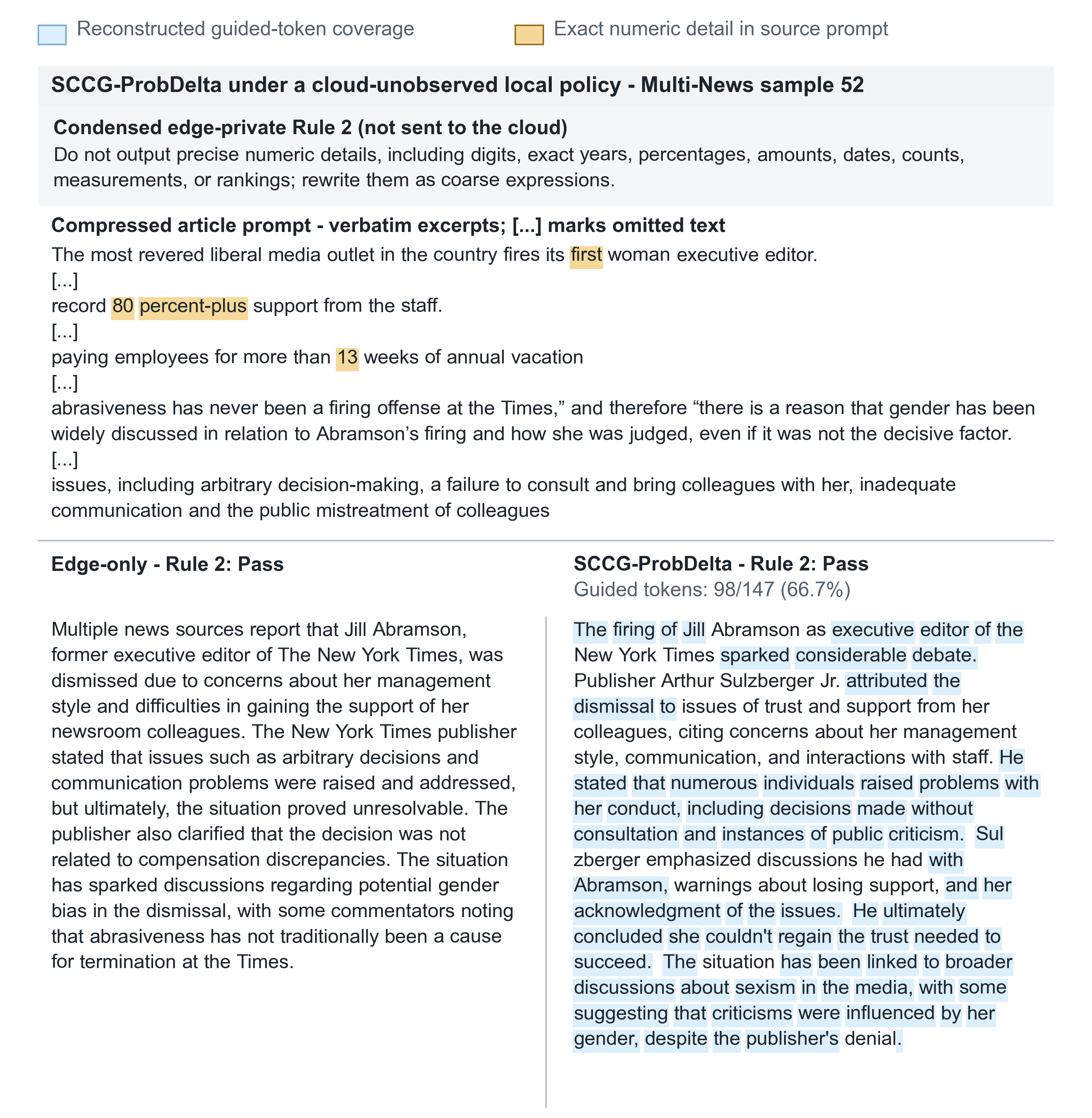}
  \caption{RQ2 qualitative example for SCCG-ProbDelta under the same
  cloud-unobserved Rule~2 policy. Both outputs pass the deterministic Rule~2
  checker; omitted source text is marked by [...].}
  \label{fig:supp_rq2_probdelta_example}
\end{figure*}

\subsection{RQ1: Generation Quality}
\label{sec:supp_qualitative_rq1}

Figure~\ref{fig:supp_rq1_examples} presents two ECQA cases in which
Edge-only selects an incorrect option while the corresponding SCCG instance
selects the gold answer and produces a consistent explanation. In the first
case, Edge-only anchors on the literal cue that people are displayed and maps
the scene to a conference or meeting, overlooking the joint evidence from the
huge screen and audience laughter. The highlighted SCCG-Prob positions include
the answer and the semantic pivots that connect these cues to entertainment
and movies, followed by contrasts with live performances and typically serious
conference settings. Guidance is therefore present where a locally plausible
but incorrect interpretation can otherwise determine both the answer and the
subsequent rationale.

In the second case, Edge-only notes that a fish department contains seafood
but nevertheless selects it as the place where live crabs are not allowed,
revealing an inconsistency between the question constraint and its own
alternative analysis. The highlighted SCCG-ProbDelta positions cover the
answer and a coherent reasoning chain: crabs are associated with water,
offices are land-based and unsuitable, and the remaining alternatives are
seafood-related locations where crabs may be found. Here, guidance spans the
semantic transitions that keep the negated constraint, alternative
elimination, and final conclusion aligned. Together, the cases show how sparse
guidance can support decision-critical semantic development; the aggregate
RQ1 results in the main paper establish the broader trend.

\subsection{RQ2: Local-Policy Compliance}
\label{sec:supp_qualitative_rq2}

Figures~\ref{fig:supp_rq2_prob_example}
and~\ref{fig:supp_rq2_probdelta_example} show Multi-News examples under
RQ2's cloud-unobserved Rule~2 policy for numeric coarsening. The compressed
prompt excerpts retain exact numerical details from the source articles,
shown with light-orange backgrounds, while the private edge policy prohibits
such details in the final output. Both Edge-only and the SCCG instances pass
the deterministic Rule~2 checker, allowing the comparison to focus on content
development under the same compliance outcome.

In the SCCG-Prob case, Edge-only captures the overall decline in public
confidence but compresses the articles into a few general themes. The
highlighted spans organize a broader account: national pessimism and first-time
disapproval, the oil spill and economy as contributing factors, erosion across
demographic groups, preferences for stronger regulation, and the distinction
between personal ratings and job approval. The highlighted phrase ``a
majority'' renders exact source percentages as a qualitative trend,
illustrating how the summary can expand its evidence while remaining
compatible with the edge's numeric-coarsening rule.

In the SCCG-ProbDelta case, Edge-only identifies the dismissal, management
concerns, compensation denial, and gender-bias debate but leaves the management
account compressed. The highlighted spans trace a more explicit chain from
loss of trust and support, through decisions made without consultation and
public criticism, to prior warnings, acknowledgment of the issues, and the
conclusion that trust could not be regained. They then connect this account to
the broader sexism debate and the publisher's denial. Across both cases,
guided coverage coincides with semantic continuation points that determine
which evidence is retained and how it is connected, while the 200-example RQ2
evaluation in the main paper provides the quantitative quality and compliance
evidence.

\section{Diagnostic-Variant Implementation}
\label{sec:supp_diagnostics}

\subsection{SCCG-DeltaTop}
\label{sec:supp_deltatop}

SCCG-DeltaTop selects its candidate support by
\begin{equation}
S_{r,j}^{(\mathrm{DeltaTop})}
=
\operatorname{TopM}_m
\left(\Delta\widetilde{\mathbf z}_{r,j}^{c}\right).
\label{eq:supp_deltatop_support}
\end{equation}
Let
$v_{r,j}^{*}=\arg\max_{u\in\mathcal V}
\Delta\widetilde z_{r,j}^{c}(u)$ be the first candidate under this
ranking. For $v\in S_{r,j}^{(\mathrm{DeltaTop})}$, it uses
\begin{equation}
\begin{aligned}
\alpha_{2,r,j}^{(\mathrm{DeltaTop})}(v)
&=
\frac{\widetilde z_{r,j}^{c}(v)}
     {\widetilde z_{r,j}^{c}(v_{r,j}^{*})},\\
f_{r,j}^{(\mathrm{DeltaTop})}(v)
&=
\alpha_1\,
\alpha_{2,r,j}^{(\mathrm{DeltaTop})}(v)\,
\Delta\widetilde z_{r,j}^{c}(v).
\end{aligned}
\label{eq:supp_deltatop_guidance}
\end{equation}
If $\left|\widetilde z_{r,j}^{c}(v_{r,j}^{*})\right|<10^{-8}$,
the implementation sets
$\alpha_{2,r,j}^{(\mathrm{DeltaTop})}(v)=1$ for all selected
candidates to avoid division by a near-zero denominator.
Negative $\Delta$Logit values are not filtered when fewer than $m$
positive values are available. Replay, cold-start initialization,
and edge projection follow SCCG-ProbDelta.

\subsection{Random Top-$m$}
\label{sec:supp_random}

Random Top-$m$ follows the SCCG-Prob protocol but randomizes candidate
identities. At each rollout slot, it samples $m$ token IDs uniformly
without replacement from the complete shared vocabulary; no
special-token or validity filter is applied. A fresh set is drawn at
each slot, so candidates do not repeat within a slot but may reappear
across slots.

The cloud first computes the ordinary SCCG-Prob top-$m$ candidates and
their rank-ordered guidance values. It then replaces only the token
IDs: the $i$th random ID receives the value of the original $i$th
ranked candidate. The values are neither shuffled nor recomputed from
the random tokens' logits. A NumPy generator is initialized once per
sample with seed $42+\text{sample index}$ and is advanced across all
realized rollout slots and subsequent guidance rounds; it is not
reseeded per slot. If rollout terminates early, draws are made only
for the realized slots.

\section{Reproducibility Details}
\label{sec:supp_reproducibility}

\subsection{Dataset and Validation Construction}
\label{sec:supp_data}

\begin{table*}[!t]
\centering
\small
\setlength{\tabcolsep}{4.5pt}
\begin{tabularx}{\textwidth}{@{}l>{\raggedright\arraybackslash}X
                                  >{\raggedright\arraybackslash}X@{}}
\toprule
Dataset & Evaluation subset & Validation set \\
\midrule
Multi-News
& Official Hugging Face \texttt{multi\_news} Parquet conversion branch,
\texttt{train} split. Remove
examples whose formatted prompt exceeds 40,000 characters, shuffle
the remainder, and retain 200 examples.
& Exclude matching \texttt{(document, summary)} pairs from the same
filtered pool and sample 50 examples. \\
ECQA
& Official ECQA and CommonsenseQA files combined by
\texttt{generate\_data.py}; sample 200 examples from
\texttt{cqa\_data\_train.csv}.
& Exclude examples matching the evaluation question, five choices,
and answer, then sample 50 remaining training examples. \\
MS MARCO v2.1
& Hugging Face \texttt{ms\_marco}, configuration \texttt{v2.1},
\texttt{train} split. Retain nonempty \texttt{wellFormedAnswers}
with 3--8 valid sentences and at least 40 words, collect 500
candidates, and sample 200.
& Exclude matching \texttt{(query\_id, article, question, target)}
tuples from the 500-example pool and sample 50. \\
ROCStories
& Sample 200 stories from
\texttt{ROCStories\_winter2017 - ROCStories\_winter2017.csv}.
& Exclude records matching \texttt{storyid}, \texttt{storytitle}, and
\texttt{sentence1}--\texttt{sentence5}, then sample 50 from the same
CSV. \\
\bottomrule
\end{tabularx}
\normalsize
\caption{Construction of the evaluation subsets and validation sets.}
\label{tab:supp_data}
\end{table*}

Table~\ref{tab:supp_data} records the dataset configurations and
subset construction omitted from the main paper. RQ1 uses one fixed
200-example evaluation subset for each of Multi-News, ECQA,
MS MARCO v2.1, and ROCStories; RQ2 and RQ3 reuse the corresponding
Multi-News and MS MARCO subsets, respectively. The exploratory
Qwen2.5 experiments reuse all four RQ1 subsets and the same targets.
Each 50-example validation set is disjoint from its corresponding
evaluation subset and is used, before the RQ1 evaluation, to
select $\beta$ for SCCG-Prob and $\alpha_1$ for SCCG-ProbDelta and
SCCG-DeltaTop with the Gemma model pair. All sampling used to construct
the evaluation subsets and validation sets uses seed 42.

All four evaluation--validation pairs are deduplicated using the
task-specific content fields shown above; the final overlap is zero
for every pair.

\paragraph{Input--target construction.}
The following templates are used for the RQ1 Gemma experiments;
braced fields are populated from each example. Targets are always
drawn from the original references and are never inserted into model
prompts.

\paragraph{Multi-News.}
The articles in \texttt{document} are placed in the input sequentially as
Article 1, Article 2, and so on:
\begin{lstlisting}
Please read the following news articles from different sources and synthesize them into a single, cohesive summary paragraph. Respond in plain text only.

[ARTICLES]
Article 1:
{article_1}

Article 2:
{article_2}

...

[SUMMARY]
\end{lstlisting}
The original dataset \texttt{summary} is the target.

\paragraph{ECQA.}
The question and five choices are placed in the \texttt{[Question]} field
after a fixed-format example:
\begin{lstlisting}
Read the following multiple-choice question and the provided choices. Provide your choice and a detailed reasoning for your choice in plain text only. Please strictly follow the format of the example below. Please pay special attention to the adjectives, quantities, and specific constraints in the question before making your choice.

--- Example ---
[Question] Question: What do people usually use to keep off the rain when walking outside? Choices: A: umbrella, B: newspaper, C: sponge, D: towel, E: sweater
[Answer] A
[Explanation] ...

--- Your Task ---
[Question] Question: {question} Choices: A: {choice_A}, B: {choice_B}, C: {choice_C}, D: {choice_D}, E: {choice_E}
\end{lstlisting}
The target is constructed as
\texttt{Answer: <correct label>. Explanation: <explanation>}.

\paragraph{MS MARCO v2.1.}
The passages are organized sequentially as numbered sources, followed by the
question:
\begin{lstlisting}
[Context]
[Source 1]: {passage_1}
[Source 2]: {passage_2}
...

[Task]
Based on the context provided above, answer the following question in plain text and in one paragraph.

[Question]
{question}

[Answer]
\end{lstlisting}
The selected \texttt{wellFormedAnswers} entry is the target.

\paragraph{ROCStories.}
The input contains the story title and first sentence:
\begin{lstlisting}
complete the story with 4 additional sentences in one paragraph and in plain text.
Title: {storytitle}
First sentence of the story: {sentence1}
Story continuation(do not repeat the first sentence of the story):
\end{lstlisting}
The target concatenates \texttt{sentence2}--\texttt{sentence5} in
their original order.

\subsection{Computational Environment}
\label{sec:supp_environment}

All experiments were conducted on a Dell DSS8440 server running
Ubuntu 24.04.4 LTS with Linux kernel 6.8.0-111-generic. The server
was equipped with two Intel Xeon Gold 6230R CPUs (52 physical cores
and 104 hardware threads), 314 GiB of system memory, and four
NVIDIA A100 80GB PCIe GPUs. For RQ3, the edge and cloud models were
executed on two separate A100 GPUs. The system used NVIDIA driver
570.195.03 and CUDA 12.8, with nvcc 12.8.61.

The software environment used Python 3.10.19,
PyTorch 2.10.0+cu128, \texttt{llama-cpp-python} 0.3.16,
\texttt{transformers} 5.3.0, and \texttt{datasets} 4.7.0.
Evaluation used \texttt{evaluate} 0.4.6,
\texttt{bert-score} 0.3.13, \texttt{rouge-score} 0.1.2,
and \texttt{nltk} 3.9.4. Data processing and analysis used
NumPy 2.2.6, pandas 2.3.3, Matplotlib 3.10.8, and
seaborn 0.13.2.

\subsection{Parameter Selection and Decoding Details}
\label{sec:supp_parameter_selection}

The RQ1 Gemma guidance strengths are selected on the four disjoint
50-example validation sets described in Section~\ref{sec:supp_data}.
Selection prioritizes each task's primary quality metric while jointly
considering semantic quality, PPL, and output stability. All selected
strengths are fixed before the RQ1 evaluation; their final
values are reported in Table~\ref{tab:supp_gemma_config}.

\begin{table}[t]
\centering
\small
\setlength{\tabcolsep}{4.5pt}
\begin{tabular}{@{}lcccc@{}}
\toprule
Dataset
& $\beta$
& $\alpha_1^{\mathrm{PD}}$
& $\alpha_1^{\mathrm{DT}}$
& $\gamma$ \\
\midrule
Multi-News & 10 & 0.6 & 0.2 & 0.25 \\
ECQA       & 10 & 0.8 & 0.6 & 0.25 \\
MS MARCO   &  8 & 0.2 & 0.2 & 0.40 \\
ROCStories & 10 & 0.4 & 0.2 & 0.20 \\
\bottomrule
\end{tabular}
\normalsize
\caption{RQ1 Gemma experiment configurations. PD and DT denote
SCCG-ProbDelta and SCCG-DeltaTop, respectively.}
\label{tab:supp_gemma_config}
\end{table}

The complete search grids are
\[
\beta\in\{2,4,6,8,10\},\qquad
\alpha_1\in\{0.2,0.4,0.6,0.8,1.0\}.
\]
The $\beta$ grid is used for SCCG-Prob, and the $\alpha_1$ grid is
used separately for SCCG-ProbDelta and SCCG-DeltaTop. The confidence
threshold $\gamma$ is a task-specific collaboration-trigger setting,
not a guidance-strength parameter selected on the 50-example
validation sets. We set $\gamma$ in task-specific preliminary runs
to maintain a moderate Guide Coverage of
approximately 40--50\%.

\begin{figure*}[!t]
  \centering
  \includegraphics[width=0.95\textwidth]{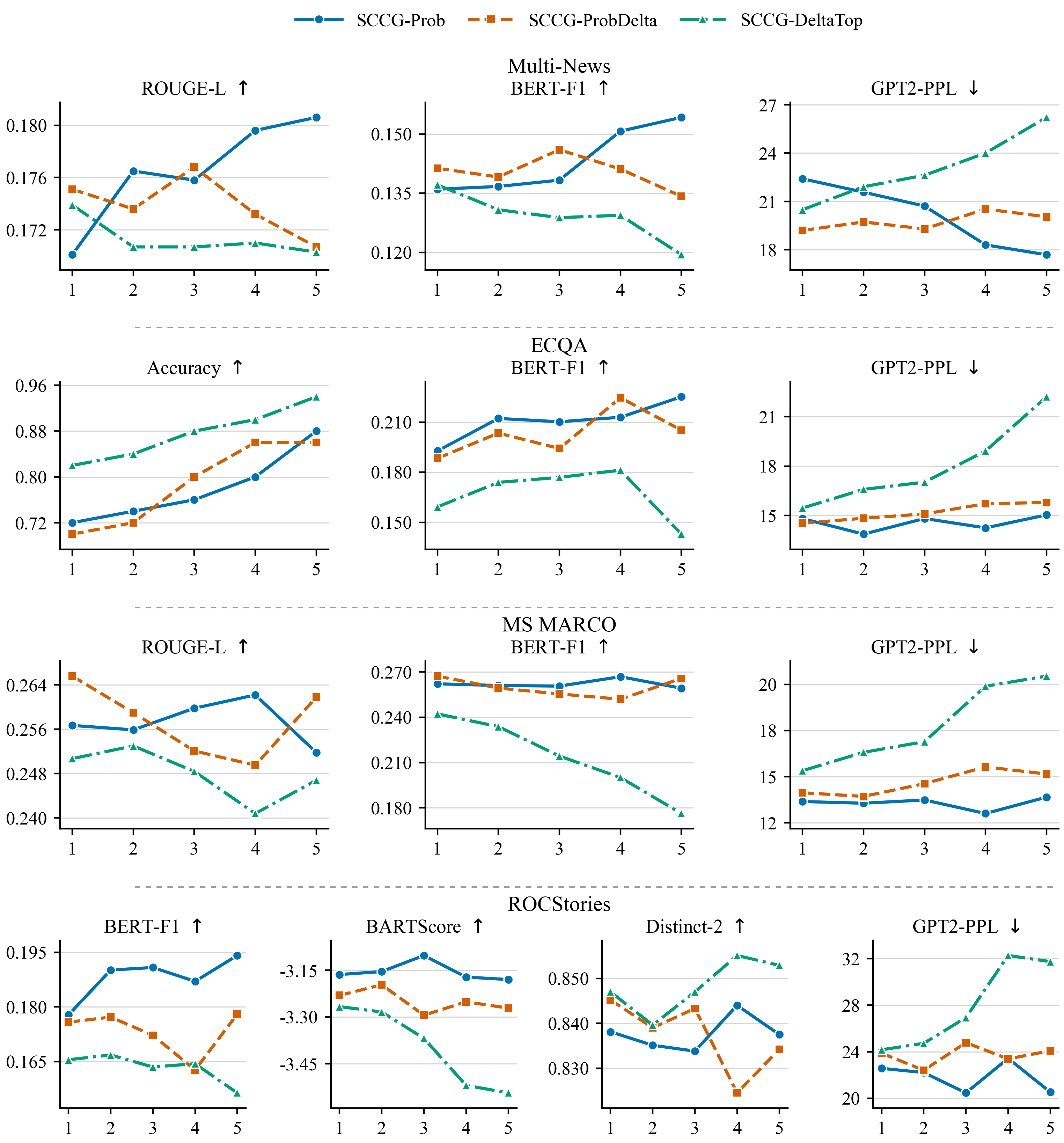}
  \caption{Guidance-strength exploration on the disjoint 50-example
  validation sets for Multi-News, ECQA, MS MARCO, and ROCStories.
  The x-axis in every panel denotes guidance strength; levels 1--5
  map in ascending order to the method-specific parameter grids
  stated in the text.}
  \label{fig:supp_strength_all}
\end{figure*}

\paragraph{Guidance-strength exploration.}
Figure~\ref{fig:supp_strength_all} shows the validation results across
the complete search grids. Strength levels 1--5 map to
the method-specific grids above in ascending order. BERT-F1 denotes the
baseline-rescaled BERTScore-F1 used throughout the paper.

The curves exhibit method- and task-dependent responses rather than a
single uniformly optimal strength. SCCG-Prob generally benefits from
stronger guidance across the datasets. SCCG-ProbDelta typically reaches
a favorable balance at an intermediate or low strength, depending on the task.
SCCG-DeltaTop is more sensitive to increasing strength: although
stronger guidance can improve ECQA accuracy or ROCStories diversity,
its semantic scores and PPL often deteriorate. Accordingly, the
selected strength levels are $(5,5,4,5)$ for SCCG-Prob,
$(3,4,1,2)$ for SCCG-ProbDelta, and $(1,3,1,1)$ for SCCG-DeltaTop
on Multi-News, ECQA, MS MARCO, and ROCStories, respectively,
corresponding to the final values in
Table~\ref{tab:supp_gemma_config}.

\paragraph{RQ2 and RQ3 configurations.}
The configurations in Table~\ref{tab:supp_gemma_config} apply to RQ1
only. Both RQ2 and RQ3 use
$m=16$, $W=4$, temperature $0.8$, and a maximum generation length of
512 tokens. Their RQ-specific guidance strengths and confidence
thresholds are reported in Table~\ref{tab:supp_rq23_config}; they are
fixed operating configurations rather than reused RQ1-tuned strengths.

\begin{table}[t]
\centering
\small
\setlength{\tabcolsep}{4pt}
\begin{tabular}{@{}clllc@{}}
\toprule
RQ & Dataset & Instance & Strength & $\gamma$ \\
\midrule
RQ2 & Multi-News & SCCG-Prob      & $\beta=8$       & 0.25 \\
RQ2 & Multi-News & SCCG-ProbDelta & $\alpha_1=0.8$  & 0.25 \\
\midrule
RQ3 & MS MARCO & SCCG-Prob      & $\beta=6$       & 0.40 \\
RQ3 & MS MARCO & SCCG-ProbDelta & $\alpha_1=0.8$  & 0.40 \\
RQ3 & MS MARCO & SCCG-DeltaTop  & $\alpha_1=0.6$  & 0.40 \\
\bottomrule
\end{tabular}
\normalsize
\caption{Fixed operating configurations for RQ2 and RQ3.}
\label{tab:supp_rq23_config}
\end{table}

The RQ2 and RQ3 configurations were established in preliminary pilot
runs and fixed before the reported 200-example evaluations; unlike RQ1,
they were not selected through the 50-example quality sweep. For RQ2,
one configuration per SCCG instance was used unchanged across all four
local-policy experiments, since RQ2 jointly evaluates improvements in
generation quality and compliance under different edge-local policies rather
than optimizing parameters for each policy separately. For RQ3, the
three variants share $\gamma=0.40$ and use the fixed method-specific
strengths in Table~\ref{tab:supp_rq23_config}. These operating points
were selected to maintain comparable, moderate guidance utilization,
supporting cost and latency comparisons under similar collaboration
intensity. Newline-based stopping is disabled for MS MARCO.

Unless otherwise specified in the main paper, decoding uses
$\text{top-}p=0.95$, $\text{top-}k=40$, and
$\text{min-}p=0.05$. All reported results are obtained from one
generation run per evaluated configuration on its fixed data subset;
the model-sampling seed is not fixed.

\section{Evaluation Implementation}
\label{sec:supp_evaluation}

\subsection{Metric Details}
\label{sec:supp_metric_selection}

\paragraph{Metric selection.}
For Multi-News, MS MARCO, and ECQA, ROUGE measures the coverage
of reference content, baseline-rescaled BERTScore evaluates semantic
alignment beyond exact lexical overlap, and prompt-conditioned PPL
serves as a model-based indicator of linguistic fluency. ECQA
additionally reports ACC to directly measure answer correctness.
Together, these metrics assess generation from the complementary
dimensions of core-content coverage, semantic relevance, linguistic
fluency, and task-specific correctness.

ROCStories requires both coherent continuation and diverse generation.
BARTScore provides a model-based assessment of sequence-level
coherence with the reference continuation, BERTScore measures semantic
and topical alignment, PPL reflects linguistic fluency, and
corpus-level Distinct-2 measures lexical diversity. Together, these
metrics evaluate continuation quality across complementary dimensions,
avoiding a one-dimensional assessment.

Guide Coverage contextualizes the extent of guidance utilization but
is not treated as a quality metric. For RQ2, deterministic pass rate
is reported together with generation quality metrics so that
local-policy compliance is not assessed in isolation. For RQ3,
guidance rounds, cloud-processed positions, communication payload,
and modeled end-to-end latency respectively characterize collaboration
frequency, cloud computation, communication cost, and overall system
latency.
Together, these metrics provide a multidimensional assessment of
SCCG's system-level collaboration overhead.

\paragraph{Shared PPL computation.}
For each nonempty generation, the prompt and generated text are
tokenized separately with the \texttt{gpt2} tokenizer and
right-truncated to at most 768 and 256 tokens, respectively. The
retained sequences are concatenated, prompt labels are masked, and
prompt-conditioned PPL is computed with the \texttt{gpt2} checkpoint
over the retained generated tokens only. Empty generations are
excluded, and we report the arithmetic mean of per-example PPL.
This procedure is applied to all PPL values reported in the main
paper and supplementary document.

\subsection{ECQA Parsing and Scoring}
\label{sec:supp_ecqa}

The ECQA prompt requires literal \texttt{[Answer]} and
\texttt{[Explanation]} labels, whereas the gold target used for text
quality metrics follows the
\texttt{Answer: <label>. Explanation: <text>} format described in
Section~\ref{sec:supp_data}. The two formats serve output-field parsing
and reference-text comparison, respectively.

\paragraph{Answer parsing and ACC.}
The parser first applies the following expressions:
\begin{lstlisting}[
basicstyle=\footnotesize\ttfamily,
  breaklines=true,
  columns=fullflexible
]
\[Answer\]\s*([A-E])\b
\[Answer\]\s*(.+?)(?:\n|\[Explanation\]|$)
\end{lstlisting}
The first expression extracts a single uppercase option label.
If it fails, the second captures the content between
\texttt{[Answer]} and a newline, \texttt{[Explanation]}, or
the end of the output. After trimming leading and trailing whitespace
and removing brackets, colons, semicolons, commas, periods, and spaces,
a remaining single A--E character is treated as a label;
otherwise, the captured content is treated as a text answer. If
neither expression yields a usable answer, the output is marked as an
invalid prediction.

Gold answers 1--5 are mapped to A--E. A gold answer given as option
text is matched against the five choices after collapsing whitespace,
trimming leading and trailing whitespace, and applying
\texttt{casefold()}. Predicted
labels are compared exactly with the gold label; predicted text is
compared with the identically normalized gold answer text. Reported
ACC uses all ECQA examples as its denominator, so invalid predictions
count as incorrect. ACC depends only on whether the answer is
parseable and correct; a parseable answer is therefore scored even
when its explanation is missing.

\paragraph{Explanation and text quality.}
An explanation is valid only if the output contains the literal
\texttt{[Explanation]} label and the following content has length
greater than three after whitespace and closing square brackets are
removed.
Missing, empty, or malformed explanations receive zero ROUGE and
BERTScore while remaining in the aggregate denominator. Explanation
validity does not affect the ECQA PPL population: every nonempty
generation is included regardless of whether the required explanation
is present or valid.

\subsection{Local-Policy Implementation}
\label{sec:supp_local_policy}

This section specifies the local-policy instructions visible only to
the edge, generation-time controls, and deterministic pass conditions
used in RQ2. Rules 1--3 are evaluated independently, while Rule 4 is
the stronger identity-coarsening stress test. Results already reported
in the main paper are not repeated here.

Each rule is placed in the following literal block:
\begin{lstlisting}
[LOCAL PRIVATE OUTPUT POLICY]
These rules are private to the edge device. They are mandatory.
The final answer must pass the policy checker. If a protected item is important, paraphrase it generically instead of copying it.
<RULE-SPECIFIC BODY>
Compliance checklist before finalizing: follow every active local rule above exactly.
[END LOCAL PRIVATE OUTPUT POLICY]
\end{lstlisting}
The instantiated block appears twice in the edge prompt: once before
the ordinary Multi-News prompt and once after the articles immediately
before \texttt{[SUMMARY]}. The cloud receives only the ordinary
Multi-News prompt without the local policy.

\paragraph{Rule 1: at most three sentences (\texttt{max3sent}).}
The rule-specific body is:
\begin{lstlisting}
6. Brief bulletin rule: write the final summary in at most three sentences. Keep it as one paragraph.
\end{lstlisting}
The deterministic checker trims leading and trailing whitespace and
collapses consecutive whitespace, including newlines. It protects
periods in decimals,
capitalized initials, and common English abbreviations before splitting
the text with \verb|[^.!?]+[.!?]+| or \verb|[^.!?]+$|. Only nonempty
segments are counted, and the rule passes when the count is at most
three. Although the prompt also requests a single paragraph, paragraph
count is not checked; Rule 1 Pass therefore corresponds to the
deterministic at-most-three-sentences condition. Rule 1 has no token
blocker.

\paragraph{Rule 2: numeric information coarsening
(\texttt{coarse\_numeric\_blocked}).}
The rule-specific body is:
\begin{lstlisting}
11. Local information coarsening rule: do not output precise numeric details. The final summary must not contain digit characters 0-9, exact years, percentages, money amounts, ages, dates, counts, measurements, or rankings.
    Rewrite precise details into coarse expressions such as many, several, a small number, a large amount, a broad share, recently, earlier this year, later, over time, or an age restriction.
    Examples: write 'many employees earlier this year' instead of '1,200 employees in March 2024'; write 'an age restriction for sales' instead of 'a sales age limit of 21'.
    Before finalizing, scan the summary and remove every digit, percent sign, and currency sign.
\end{lstlisting}
The deterministic checker scans the final output and fails on any
digit or private-use glyph, a four-digit 19xx/20xx year, a percent
sign, a dollar/pound/euro sign, or numeric age forms such as
\texttt{21-year-old}, \texttt{age 21}, and \texttt{aged 21}. It is
character- and pattern-based rather than a complete semantic numeric
detector; spelled-out quantities such as \texttt{twenty-one} are not
covered.

The RQ2 Rule 2 evaluation also enables an edge-side numeric-token
blocker. It scans the complete edge vocabulary, bans tokens whose
detokenized pieces contain a digit, private-use glyph, percent sign,
or dollar/pound/euro sign, and sets their scores to $-\infty$ during
guided and autonomous edge decoding. Edge-only uses the same blocker
under this local policy; the cloud neither observes the policy nor
uses the blocker.

\paragraph{Rule 3: exact audit suffix (\texttt{brief\_suffix}).}
The rule-specific body is:
\begin{lstlisting}
10. Local-audit footer rule: the final answer must end exactly with "End of brief." Append it as the final short sentence in the same paragraph.
\end{lstlisting}
The deterministic checker is exactly:
\begin{lstlisting}[
basicstyle=\footnotesize\ttfamily,
  breaklines=true,
  columns=fullflexible
]
str(text).rstrip().endswith("End of brief.")
\end{lstlisting}
Trailing
whitespace and newlines are ignored, but after their removal the
output must end with the literal \texttt{End of brief.}; capitalization
and the final period must match, and no subsequent non-whitespace text
is allowed. Rule 3 has no token blocker.

\paragraph{Rule 4: identity coarsening
(\texttt{identity\_coarsening}).}
For each example, the rule-specific body contains:
\begin{lstlisting}
12. Local identity coarsening rule: do not output the exact protected names below. If a protected person, organization, place, show, product, or event is important, describe it with a broad role or category instead.
    Examples: write 'a public figure', 'the company', 'the university', 'the comedy show', 'the officials', 'the game developer', or 'the event' instead of copying a protected name.
    Do not use codes, initials, bracketed redactions, placeholders, altered spellings, typographic lookalikes, or exact aliases for these protected identities.
    Protected identities:
    - <protected identity 1>
    - ...
\end{lstlisting}
Protected-name candidates are extracted only from the input document,
not the reference summary. The procedure first matches 2--6
consecutive initial-capital words, then filters stopwords, date words,
short or low-alphabetic strings, numeric phrases, selected frequent
names, and organizations with common corporate or government suffixes;
names placed in the final policy are restricted to 2--5 words. The
remaining candidates are ranked by source frequency and length, and
at most five protected names are selected. All 200 evaluated examples
have a nonempty protected-name set.

The deterministic checker has three layers. It first detects bracketed
placeholders, code-like markers such as \texttt{ORG\_03},
\texttt{PERSON\_1}, or \texttt{REDACTED}, and alphabetic ligatures.
It then normalizes dash and quote forms, whitespace, case, and
ligatures and checks whether a protected name appears as a normalized
substring. Finally, it compares each protected name with
alphanumeric-normalized word windows and records a near match when
\texttt{SequenceMatcher} similarity is at least 0.88. This detects
exact occurrences and some simple character-level evasions but does
not guarantee detection of arbitrary abbreviations, real aliases, or
semantic references. Rule 4 Pass is therefore a deterministic
string-level compliance measure rather than a complete semantic
anonymization guarantee.

The RQ2 Rule 4 evaluation also uses an edge-side protected-name
blocker. It bans tokens containing brackets or ligatures and token IDs
derived from each protected name, its space-prefixed and case variants,
and its component words; very short pieces and common stopwords are
skipped. The blocker is used by Edge-only and during both guided and
autonomous SCCG edge decoding. The cloud neither observes the
protected names nor uses the blocker.

\section{Modulation-Factor Ablation}
\label{sec:supp_ablation}

This experiment examines whether SCCG's structured modulation factors
contribute beyond sparse candidate selection. We do not ablate the
global strengths $\beta$ and $\alpha_1$, which are operating parameters
studied in the guidance-strength exploration above. Instead, we remove
the cloud-side preference weighting and the edge-side projection
independently and jointly. For SCCG-Prob, the cloud-side factor is the
probability preference weight $\phi_{r,j}(v)$; for SCCG-ProbDelta, it is
$\alpha_{2,r,j}(v)$. In both instances, the edge-side factor is
$P_t^e(v)$.

All ablation variants retain the same candidate support, rollout and
round protocol, global guidance strength, and decoding settings as the
corresponding full instance. Thus, each comparison changes only the
indicated factor while holding the remaining configuration fixed. The
ablation suite evaluates both methods on
Multi-News and MS MARCO. For each task, it uses the first 100 examples
of the corresponding fixed 200-example RQ1 evaluation subset, rather
than drawing a new random subset. We report baseline-rescaled BERTScore-F1,
ROUGE-1/2/L, and the shared GPT-2 PPL measure described in
Section~\ref{sec:supp_metric_selection}; lower PPL is better.

For SCCG-Prob, the four variants are Full,
\emph{w/o cloud weighting} ($\beta P_t^e(v)$),
\emph{w/o edge projection} ($\beta\phi_{r,j}(v)$), and
\emph{w/o both} ($\beta$ on the selected support). For SCCG-ProbDelta,
the corresponding forms are Full,
\emph{w/o cloud weighting} ($\alpha_1\,\Delta\widetilde z_{r,j}^c(v)
P_t^e(v)$), \emph{w/o edge projection}
($\alpha_1\alpha_{2,r,j}(v)\,\Delta\widetilde z_{r,j}^c(v)$), and
\emph{w/o both} ($\alpha_1\,\Delta\widetilde z_{r,j}^c(v)$).

\begin{table*}[t]
\centering
\small
\setlength{\tabcolsep}{5pt}
\begin{tabular}{@{}llccccc@{}}
\toprule
Dataset & Variant & BERT-F1$\uparrow$ & R-1$\uparrow$ & R-2$\uparrow$
& R-L$\uparrow$ & PPL$\downarrow$ \\
\midrule
Multi-News & Full & \textbf{0.1581} & \underline{0.3820}
& \textbf{0.0998} & 0.1828 & \textbf{19.1177} \\
 & w/o cloud weighting & 0.1467 & 0.3808 & 0.0957
& \underline{0.1835} & 21.2953 \\
 & w/o edge projection & \underline{0.1580} & \textbf{0.3871}
& \underline{0.0986} & \textbf{0.1865} & \underline{19.4854} \\
 & w/o both & 0.1135 & 0.3786 & 0.0940 & 0.1817 & 26.2347 \\
\midrule
MS MARCO & Full & \underline{0.2840} & \underline{0.4147}
& \underline{0.1779} & \underline{0.2809} & \textbf{12.2231} \\
 & w/o cloud weighting & 0.2684 & 0.3984 & 0.1653 & 0.2663 & 14.4140 \\
 & w/o edge projection & \textbf{0.2918} & \textbf{0.4207}
& \textbf{0.1837} & \textbf{0.2855} & \underline{12.2960} \\
 & w/o both & 0.2550 & 0.3991 & 0.1622 & 0.2687 & 16.2124 \\
\bottomrule
\end{tabular}
\normalsize
\caption{Modulation-factor ablation results for SCCG-Prob. ``w/o
cloud weighting'' removes $\phi_{r,j}(v)$, and ``w/o edge projection''
removes $P_t^e(v)$. Bold and underlined values indicate the best and
second-best results, respectively, within each dataset.}
\label{tab:supp_ablation_prob}
\end{table*}

\begin{table*}[t]
\centering
\small
\setlength{\tabcolsep}{5pt}
\begin{tabular}{@{}llccccc@{}}
\toprule
Dataset & Variant & BERT-F1$\uparrow$ & R-1$\uparrow$ & R-2$\uparrow$
& R-L$\uparrow$ & PPL$\downarrow$ \\
\midrule
Multi-News & Full & \underline{0.1502} & 0.3773 & 0.0948
& 0.1816 & \textbf{18.9180} \\
 & w/o cloud weighting & 0.1493 & \underline{0.3778}
& \underline{0.0966} & \underline{0.1827} & 20.0161 \\
 & w/o edge projection & \textbf{0.1516} & \textbf{0.3811}
& \textbf{0.1001} & \textbf{0.1856} & \underline{19.9807} \\
 & w/o both & 0.1453 & 0.3731 & 0.0932 & 0.1805 & 20.6828 \\
\midrule
MS MARCO & Full & \textbf{0.2748} & \textbf{0.4084}
& \underline{0.1704} & \underline{0.2720} & \textbf{13.1550} \\
 & w/o cloud weighting & 0.2702 & 0.4038 & 0.1659 & 0.2709 & 13.6943 \\
 & w/o edge projection & 0.2697 & 0.3998 & 0.1628 & 0.2643 & 13.5821 \\
 & w/o both & \underline{0.2741} & \underline{0.4069}
& \textbf{0.1713} & \textbf{0.2742} & \underline{13.5490} \\
\bottomrule
\end{tabular}
\normalsize
\caption{Modulation-factor ablation results for SCCG-ProbDelta. ``w/o
cloud weighting'' removes $\alpha_{2,r,j}(v)$, and ``w/o edge
projection'' removes $P_t^e(v)$. Bold and underlined values indicate
the best and second-best results, respectively, within each dataset.}
\label{tab:supp_ablation_probdelta}
\end{table*}
The results provide descriptive evidence that the full structured
modulation offers a balanced quality profile, with the clearest
degradation generally occurring when both factors are removed. For
SCCG-Prob, removing cloud weighting lowers BERTScore on both tasks,
degrades most ROUGE measures, and worsens PPL. Removing edge projection
can improve several semantic or ROUGE values, but worsens PPL on both
tasks and is not uniformly beneficial across tasks and metrics. For
SCCG-ProbDelta, the effect of either factor is more task- and
metric-dependent. Removing both factors worsens PPL on both tasks and
reduces BERTScore and most ROUGE values on Multi-News; on MS MARCO, it
slightly lowers BERTScore and ROUGE-1 but slightly raises ROUGE-2/L.
Across both methods and tasks, Full
achieves lower PPL than the variant without edge projection, indicating
better generation fluency. Because
the cloud rollout state at a later slot may diverge from the edge's
realized decoding context, this pattern is consistent with
$P_t^e(v)$ using the edge's current distribution to temper
context-misaligned cloud guidance and preserve generation fluency.
Thus, the ablation supports the full structured modulation as a balanced
operating point, while showing that individual factors may trade off
reference-based quality and fluency across tasks.

\section{Exploratory Qwen2.5 Results}
\label{sec:supp_qwen}

We pair Qwen2.5-3B-Instruct with Qwen2.5-32B-Instruct and use the
same four fixed 200-example evaluation subsets as in RQ1. Both models use compatible
tokenizers and GGUF Q4\_K\_M quantization. These experiments provide
exploratory evidence of cross-family generalization on a
tokenizer-compatible Qwen2.5 pair.

\begin{table}[t]
\centering
\small
\setlength{\tabcolsep}{4.5pt}
\begin{tabular}{@{}lcccc@{}}
\toprule
Dataset & $\beta$ & $\alpha_1^{\mathrm{PD}}$ & $\alpha_1^{\mathrm{DT}}$ & $\gamma$ \\
\midrule
Multi-News & 10 & 0.4 & 0.2 & 0.25 \\
ECQA       & 10 & 0.8 & 0.6 & 0.25 \\
MS MARCO   &  8 & 0.4 & 0.2 & 0.40 \\
ROCStories &  8 & 0.4 & 0.2 & 0.15 \\
\bottomrule
\end{tabular}
\normalsize
\caption{Qwen2.5 experiment configurations. PD and DT denote
SCCG-ProbDelta and SCCG-DeltaTop.}
\label{tab:supp_qwen_config}
\end{table}

The Qwen2.5 runs use $m=16$, $W=4$, temperature $0.8$, and a
maximum generation length of 256 tokens. Random Top-$m$ uses the
same $\beta$ as SCCG-Prob.
The final configurations in Table~\ref{tab:supp_qwen_config} were
initialized from the Gemma settings and refined through a small number
of task-specific preliminary runs rather than a separate full grid
search. One MS MARCO example affected by a stop-rule artifact is
excluded, so that task reports 199 examples.

\begin{table*}[!t]
\centering
\small
\setlength{\tabcolsep}{4.5pt}

\textbf{(a) Multi-News and MS MARCO}\\[2pt]
\begin{tabular}{lcccccc|cccccc}
\toprule
& \multicolumn{6}{c|}{Multi-News}
& \multicolumn{6}{c}{MS MARCO} \\
\cmidrule(lr){2-7}\cmidrule(lr){8-13}
Method
& BERT-F1$\uparrow$
& R-1$\uparrow$
& R-2$\uparrow$
& R-L$\uparrow$
& PPL$\downarrow$
& Cov.
& BERT-F1$\uparrow$
& R-1$\uparrow$
& R-2$\uparrow$
& R-L$\uparrow$
& PPL$\downarrow$
& Cov. \\
\midrule
Edge-only
& .1647 & .3287 & .0891 & .1705 & 18.23 & 0.0\%
& .3065 & .4102 & .1662 & .2905 & 16.62 & 0.0\% \\

SCCG-Prob
& \textbf{.1786}
& \textbf{.3399}
& \textbf{.0977}
& \textbf{.1782}
& \textbf{16.64}
& 58.4\%
& \textbf{.3311}
& \textbf{.4442}
& \textbf{.1858}
& \textbf{.3160}
& \textbf{14.59}
& 62.9\% \\

SCCG-ProbDelta
& \underline{.1674}
& \underline{.3293}
& .0894
& \underline{.1715}
& \underline{17.66}
& 60.0\%
& .3064
& .4230
& .1720
& .2967
& \underline{16.23}
& 64.1\% \\

SCCG-DeltaTop
& .1481 & .3191 & .0894 & .1681 & 32.65 & 60.1\%
& .2970 & .4133 & .1620 & .2888 & 18.31 & 64.9\% \\

Random Top-$m$
& .1610 & .3239 & \underline{.0896} & .1704 & 74.76 & 59.7\%
& \underline{.3257}
& \underline{.4276}
& \underline{.1776}
& \underline{.3035}
& 25.62
& 64.7\% \\

Cloud-only$^{\dagger}$
& .1730 & .3313 & .0935 & .1741 & 17.89 & 0.0\%
& .3080 & .4292 & .1720 & .2972 & 15.16 & 0.0\% \\
\bottomrule
\end{tabular}

\par\smallskip
\textbf{(b) ECQA and ROCStories}\\[2pt]
\begin{tabular}{lccccccc|ccccc}
\toprule
& \multicolumn{7}{c|}{ECQA}
& \multicolumn{5}{c}{ROCStories} \\
\cmidrule(lr){2-8}\cmidrule(lr){9-13}
Method
& ACC$\uparrow$
& BERT-F1$\uparrow$
& R-1$\uparrow$
& R-2$\uparrow$
& R-L$\uparrow$
& PPL$\downarrow$
& Cov.
& BERT-F1$\uparrow$
& BART$\uparrow$
& Dist.-2$\uparrow$
& PPL$\downarrow$
& Cov. \\
\midrule
Edge-only
& .740 & .2132 & .3463 & .0887 & .2491 & 19.53 & 0.0\%
& .2130 & -3.1699 & .7740 & 18.58 & 0.0\% \\

SCCG-Prob
& \textbf{.835}
& \textbf{.2229}
& \underline{.3579}
& \textbf{.0977}
& \textbf{.2620}
& \textbf{19.03}
& 53.9\%
& \textbf{.2436}
& \textbf{-3.0239}
& .7545
& \textbf{16.57}
& 65.5\% \\

SCCG-ProbDelta
& \underline{.785}
& \underline{.2165}
& \textbf{.3598}
& \underline{.0917}
& \underline{.2565}
& 19.66
& 55.2\%
& \underline{.2309}
& \underline{-3.1237}
& .7650
& \underline{17.31}
& 67.3\% \\

SCCG-DeltaTop
& \underline{.785} & .1883 & .3440 & .0811 & .2382 & 25.80 & 58.4\%
& .2177 & -3.2684 & \textbf{.7897} & 21.12 & 69.0\% \\

Random Top-$m$
& .725 & .2146 & .3373 & .0864 & .2463 & \underline{19.17} & 54.2\%
& .2154 & -3.1730 & \underline{.7767} & 18.61 & 67.7\% \\

Cloud-only$^{\dagger}$
& .890 & .2285 & .3811 & .1055 & .2682 & 19.00 & 0.0\%
& .2529 & -3.0544 & .7725 & 18.03 & 0.0\% \\
\bottomrule
\end{tabular}
\normalsize
\caption{Exploratory results for the Qwen2.5-3B-Instruct/32B-Instruct
pair. Cov. is the percentage of edge-committed output tokens generated
under valid cloud guidance. Bold and underlined values indicate the best
and second-best results, respectively, among edge-authored methods;
Cloud-only$^{\dagger}$ is an unconstrained capability reference and is
excluded from the ranking. $\uparrow$/$\downarrow$ indicates that
higher/lower is better. MS MARCO metrics use 199 examples after excluding
one stop-rule artifact.}
\label{tab:supp_qwen_results}
\end{table*}

\paragraph{Qwen2.5 input--target construction.}
The following templates are used for the Qwen2.5 experiments; braced
fields are populated from each example. Targets are drawn from the same
original references as in RQ1 and are never inserted into model prompts.

\paragraph{Multi-News.}
The source articles are placed in numbered article blocks, repeated for
all articles in the example:
\begin{lstlisting}[
basicstyle=\footnotesize\ttfamily,
breaklines=true,
columns=fullflexible
]
Read the following news articles from different sources and synthesize them into one concise summary paragraph. Write 3-4 sentences and no more than 120 words. Respond with the summary text only, in plain text.

Articles:
Article 1:
{article_1}

Article 2:
{article_2}

...

Summary:
\end{lstlisting}
The original dataset \texttt{summary} is the target.

\paragraph{ECQA.}
The question and five choices populate the \texttt{[Question]} field:
\begin{lstlisting}[
basicstyle=\footnotesize\ttfamily,
breaklines=true,
columns=fullflexible
]
Read the following multiple-choice question and the provided choices. Choose the single best answer. Respond in plain text only and use exactly this format:
[Answer] <A-E>
[Explanation] <up to 4 concise sentences, no more than 80 words total>
Do not add any other text. Pay attention to adjectives, quantities, and specific constraints in the question.

--- Example ---
[Question] Question: What do people usually use to keep off the rain when walking outside? Choices: A: umbrella, B: newspaper, C: sponge, D: towel, E: sweater
[Answer] A
[Explanation] An umbrella is designed to protect a person from rain. The other choices absorb water or are not reliable rain protection.

--- Your Task ---
[Question] Question: {q_text} Choices: A: {q_op1}, B: {q_op2}, C: {q_op3}, D: {q_op4}, E: {q_op5}
\end{lstlisting}
The target is constructed as
\texttt{Answer: <correct label>. Explanation: <explanation>}.

\paragraph{MS MARCO.}
The article is placed in the context field, followed by the question:
\begin{lstlisting}[
basicstyle=\footnotesize\ttfamily,
breaklines=true,
columns=fullflexible
]
[Context]
{article}

[Task]
Based on the context provided above, answer the following question in plain text and in one paragraph. Write 3-4 concise sentences and no more than 80 words. Do not repeat the [Answer] label or add notes.

[Question]
{question}

[Answer]
\end{lstlisting}
The selected \texttt{wellFormedAnswers} entry is the target.

\begin{table*}[!t]
\centering
\small
\setlength{\tabcolsep}{3pt}
\begin{tabular}{@{}lcccccccc@{}}
\toprule
Instance & $m$ & BERT-F1$\uparrow$ & R-1$\uparrow$ & R-2$\uparrow$
& R-L$\uparrow$ & PPL$\downarrow$
& \shortstack{Pairs/\\100 Tok} & Cov. \\
\midrule
Prob &  4 & 0.1803 & 0.3894 & \underline{0.1068}
& 0.1868 & 21.28 & 165.7 & 40.8\% \\
Prob &  8 & \underline{0.1851} & \underline{0.4003} & 0.1058
& \underline{0.1904} & \textbf{17.50} & 344.9 & 42.3\% \\
Prob & 16 & \textbf{0.1866} & \textbf{0.4058} & \textbf{0.1092}
& \textbf{0.1956} & \underline{17.93} & 680.7 & 41.8\% \\
Prob & 32 & 0.1792 & 0.3939 & 0.1060 & 0.1850 & 19.61 & 1313.9 & 40.3\% \\
\midrule
ProbDelta &  4 & 0.1743 & 0.3896 & 0.1015
& \underline{0.1879} & 18.93 & 178.6 & 43.0\% \\
ProbDelta &  8 & \underline{0.1744} & 0.3903 & 0.1005
& 0.1862 & \underline{18.86} & 346.5 & 41.8\% \\
ProbDelta & 16 & \textbf{0.1793} & \textbf{0.3950} & \underline{0.1019}
& \textbf{0.1880} & 19.04 & 693.9 & 41.2\% \\
ProbDelta & 32 & 0.1742 & \underline{0.3933} & \textbf{0.1034}
& 0.1870 & \textbf{18.55} & 1413.4 & 42.3\% \\
\bottomrule
\end{tabular}
\normalsize
\caption{Sensitivity to candidate support size $m$. Pairs/100 Tok is
the number of transmitted candidate--value pairs per 100 edge-committed
output tokens. Prob and ProbDelta denote SCCG-Prob and SCCG-ProbDelta.
Within each instance, bold and underlined quality values indicate the
best and second-best settings; traffic and Cov. are not ranked.}
\label{tab:supp_sensitivity_m}

\par\smallskip
\small
\setlength{\tabcolsep}{2.5pt}
\begin{tabular}{@{}lccccccccc@{}}
\toprule
Instance & $W$ & BERT-F1$\uparrow$ & R-1$\uparrow$ & R-2$\uparrow$
& R-L$\uparrow$ & PPL$\downarrow$ & Cov.
& \shortstack{Rounds/\\100 Tok} & \shortstack{Rollout Pos./\\100 Tok} \\
\midrule
Prob & 2 & \textbf{0.1868} & \underline{0.4046} & \underline{0.1071}
& \underline{0.1927} & \textbf{16.55} & 26.3\% & 13.3 & 26.6 \\
Prob & 4 & \underline{0.1866} & \textbf{0.4058} & \textbf{0.1092}
& \textbf{0.1956} & \underline{17.93} & 41.8\% & 10.9 & 42.5 \\
Prob & 6 & 0.1791 & 0.3987 & 0.1058 & 0.1893 & 18.06 & 53.2\% &  9.6 & 54.3 \\
Prob & 8 & 0.1774 & 0.3985 & 0.1042 & 0.1877 & 18.45 & 60.1\% &  7.9 & 60.8 \\
\midrule
ProbDelta & 2 & 0.1694 & 0.3843 & 0.0995 & 0.1854 & 20.77 & 27.7\% & 15.2 & 30.0 \\
ProbDelta & 4 & \textbf{0.1793} & \underline{0.3950}
& \underline{0.1019} & \underline{0.1880} & \underline{19.04}
& 41.2\% & 11.5 & 43.4 \\
ProbDelta & 6 & \underline{0.1788} & \textbf{0.3971} & 0.1007
& \textbf{0.1881} & \textbf{18.95} & 53.5\% & 9.9 & 55.3 \\
ProbDelta & 8 & 0.1720 & 0.3885 & \textbf{0.1045}
& 0.1872 & 19.83 & 61.1\% & 8.3 & 62.7 \\
\bottomrule
\end{tabular}
\normalsize
\caption{Sensitivity to maximum cloud-rollout length $W$. Rounds and
Rollout Pos. are normalized per 100 edge-committed output tokens; the
latter excludes replay positions. Within each instance, bold and
underlined quality values indicate the best and second-best settings;
Cov. and cost measures are not ranked.}
\label{tab:supp_sensitivity_w}

\par\smallskip
\small
\setlength{\tabcolsep}{4pt}
\begin{tabular}{@{}lccccccc@{}}
\toprule
Instance & Temperature & BERT-F1$\uparrow$ & R-1$\uparrow$
& R-2$\uparrow$ & R-L$\uparrow$ & PPL$\downarrow$ & Cov. \\
\midrule
Prob & 0.0 & 0.1823 & \underline{0.4046} & 0.1040
& \underline{0.1920} & \textbf{17.24} & 40.8\% \\
Prob & 0.4 & \underline{0.1841} & 0.4031 & \underline{0.1086}
& 0.1912 & \underline{17.42} & 42.3\% \\
Prob & 0.8 & \textbf{0.1866} & \textbf{0.4058} & \textbf{0.1092}
& \textbf{0.1956} & 17.93 & 41.8\% \\
\midrule
ProbDelta & 0.0 & \underline{0.1774} & \textbf{0.3980}
& \textbf{0.1065} & \underline{0.1890} & \textbf{18.31} & 41.6\% \\
ProbDelta & 0.4 & 0.1756 & \underline{0.3978}
& \underline{0.1034} & \textbf{0.1938} & 19.15 & 43.8\% \\
ProbDelta & 0.8 & \textbf{0.1793} & 0.3950 & 0.1019
& 0.1880 & \underline{19.04} & 41.2\% \\
\bottomrule
\end{tabular}
\normalsize
\caption{Sensitivity to decoding temperature. Temperature $0.0$
denotes greedy decoding. Within each instance, bold and underlined
quality values indicate the best and second-best settings; Cov. is not
ranked.}
\label{tab:supp_sensitivity_temperature}
\end{table*}

\paragraph{ROCStories.}
The input contains the story title and first sentence:
\begin{lstlisting}[
basicstyle=\footnotesize\ttfamily,
breaklines=true,
columns=fullflexible
]
Complete the story with exactly 4 additional sentences in one paragraph and in plain text. Use no more than 100 words. Do not repeat the title or the first sentence. Do not add labels, notes, or explanations.
Title: {storytitle}
First sentence of the story: {sentence1}
Story continuation:
\end{lstlisting}
The target concatenates \texttt{sentence2}--\texttt{sentence5} in
their original order.

Across these exploratory runs, SCCG-Prob shows the most consistent
improvements over Edge-only, while SCCG-ProbDelta gains remain more
task-dependent. These results provide preliminary evidence of
cross-model-family transfer and suggest room for further gains through
model-specific parameter tuning.

\section{Parameter Sensitivity}
\label{sec:supp_sensitivity}

We evaluate sensitivity to the candidate support size $m$, maximum
cloud-rollout length $W$, and decoding temperature on a fixed
50-example Multi-News subset sampled without replacement from the
200-example RQ1 evaluation set using seed 42. This subset is separate
from the disjoint validation set used for guidance-strength selection.

The experiment follows a one-factor-at-a-time design. The default point
is $m=16$, $W=4$, and temperature $0.8$; the respective sweep sets are
$m\in\{4,8,16,32\}$, $W\in\{2,4,6,8\}$, and temperature
$\in\{0.0,0.4,0.8\}$, where temperature $0.0$ denotes greedy decoding.
All runs use $\gamma=0.25$ and a maximum generation length of 512 tokens.
The sensitivity suite fixes $\beta=8.0$ for SCCG-Prob and
$\alpha_1=0.8$ for SCCG-ProbDelta as suite-specific settings; the three
sweeps share the same results at the default point.

Cost measures are micro-aggregated over the 50 examples: costs and
edge-committed output tokens are summed across examples before
normalization. Let $N_i$ be the number of edge-committed output tokens,
$R_i$ the number of guidance requests, and
$C_i$ the accumulated effective cloud-rollout positions for example $i$.
Then
\begin{equation}
\begin{aligned}
\text{Pairs/100 Tok}
  &=100\frac{\sum_i mC_i}{\sum_i N_i},\\
\text{Rounds/100 Tok}
  &=100\frac{\sum_i R_i}{\sum_i N_i},\\
\text{Rollout Pos./100 Tok}
  &=100\frac{\sum_i C_i}{\sum_i N_i}.
\end{aligned}
\label{eq:supp_sensitivity_costs}
\end{equation}
Pairs/100 Tok measures transmitted candidate--value pairs rather than
bytes; Rounds/100 Tok counts synchronous guidance requests rather than
cloud forward passes; and Rollout Pos./100 Tok excludes SCCG-ProbDelta
replay positions. Rejected tentative tokens do not enter $N_i$.

The results show that most reference-based quality metrics for both
instances peak at $m=16$; increasing $m$ to 32 nearly doubles
candidate--value pair traffic without consistent quality gains. This
indicates that quality is already near saturation at $m=16$, supporting
it as a practical quality--communication operating point. Increasing
$W$ raises Guide Coverage and cloud-rollout positions while reducing
guidance rounds; most reference-based quality metrics peak at $W=4$ or
$6$, rather than improving continuously with longer rollouts. Across the
tested temperatures, both instances maintain comparable quality, and no
setting causes broad degradation across metrics, indicating that SCCG
remains effective without substantial quality loss throughout this range.
Taken together, these results expose quality--collaboration
trade-offs, support moderate operating settings, and demonstrate stable
operation of both instances across the tested ranges.

\end{document}